\documentclass[10pt,twocolumn,letterpaper]{article}

\usepackage{wacv}              

\definecolor{cvprblue}{rgb}{0.21,0.49,0.74}
\usepackage[pagebackref,breaklinks,colorlinks,allcolors=cvprblue]{hyperref}

\usepackage{listings}
\usepackage{xcolor}
\usepackage{pifont}
\usepackage{multirow}
\newcommand{\cmark}{\ding{51}}%
\newcommand{\xmark}{\ding{55}}%

\lstdefinestyle{prompt}{
  basicstyle=\ttfamily\footnotesize,
  backgroundcolor=\color{gray!10},
  frame=single,
  framerule=0.5pt,
  rulecolor=\color{gray!50},
  breaklines=true,
  columns=fullflexible,
  keepspaces=true,
  showstringspaces=false
}

\def\wacvPaperID{6} 
\def\confName{PRAW}
\def\confYear{2027}

\title{Structured Multi-Modal Prompting for Vision-Language Reasoning in Complex Retail Scenes: Out-of-Stock Prediction as a Case Study}

\author{Jiuhong Xiao\thanks{This work was done during an internship at Amazon.}\\
New York University\\
{\tt\small jx1190@nyu.edu}
\and
Abhay Doke\\
Amazon\\
{\tt\small dokeabha@amazon.com}
\and
Vinod Kulathumani\\
Amazon\\
{\tt\small vkulathu@amazon.com}
}

\begin{document}
\maketitle
\begin{abstract}
Complex retail scenes, including cluttered shelves, fine-grained product variation, and unstructured layout metadata such as planograms, pose a challenging setting for vision-language reasoning. We study these challenges through Out-of-Stock (OOS) prediction as a representative case, which requires identifying the missing product. Existing approaches rely either on fine-tuned detection–recognition pipelines requiring frequent retraining as products change, or on zero-shot vision-language matching that struggles with fine-grained identification, partial visibility, and planogram integration. We present a structured multi-modal prompting framework that composes scene imagery, structured layout metadata, and auxiliary detector outputs into a unified prompt with explicit chain-of-thought reasoning, instantiated as ShelfOOSVLM. On a real-world dataset of 3,897 product instances and 637 OOS instances across 242 shelves, ShelfOOSVLM achieves 96.8\% precision and recall at the product level using annotated OOS boxes as the expert OOS-detector outputs, substantially outperforming SAM-CLIP, SAM-DINOv3, and YOLOv11-CLIP pipelines. Ablation and robustness studies reveal prompt-design principles, including the advantage of filled region masks over bounding-box overlays, the importance of ordered structured metadata, and no benefit from (possibly stale) catalog imagery. These studies also characterize where current vision-language spatial reasoning breaks down under dense multi-row layouts.
\end{abstract}    

\section{Introduction}
\label{sec:intro}

Complex retail scenes—cluttered shelves, fine-grained product variation, and unstructured layout metadata such as planograms—pose a challenging testbed for vision–language (VL) reasoning. A representative task in this setting is Out-of-Stock (OOS) prediction~\cite{wei2020deep, goldman2019precise, cai2021rethinking, chen2022unitail, melek2024datasets, pietrini2024shelf, wei2019rpc, george2014recognizing, varol2015toward}, which involves analyzing shelf imagery, comparing detected products against planograms or other reference data, and identifying missing items.
Existing approaches rely either on fine-tuned detection–recognition pipelines~\cite{goldman2019precise, cai2021rethinking, george2014recognizing, varol2015toward, chen2022unitail, pietrini2024shelf, geng2018fine}, which demand labeled data for the vast diversity of products and require retraining as products change, or on zero-shot pipelines built from foundation models~\cite{kirillov2023segment, radford2021learning, simeoni2025dinov3} that match shelf crops against text or catalog references. Both face key challenges in practical deployment:
\begin{itemize}
\item \textbf{Identification under granularity and partial visibility:} CLIP-based models distinguish broad categories (e.g., wines vs.\ cheeses) but struggle with fine distinctions in brand, flavor, or packaging, and tilted or occluded products further degrade image-to-image/text matching.
\item \textbf{Complex layouts and unstructured metadata:} Stacked items, varying product sizes, and ambiguous or shared price tags require heuristic filtering and product–catalog association, while planogram metadata is itself noisy and inconsistently formatted, demanding careful preprocessing for any pipeline to consume.
\end{itemize}
Recent Large Vision–Language Models (VLMs)~\cite{NEURIPS2023_6dcf277e, team2023gemini, achiam2023gpt, liu2024improved} offer multi-modal integration and spatial–semantic reasoning capabilities that directly address these challenges. However, their effective use in this setting depends critically on how visual and structured inputs are composed into prompts. We present a \textbf{structured multi-modal prompting framework} for zero-shot VL reasoning in complex retail scenes, composing scene imagery, structured layout metadata, and auxiliary detector outputs into a unified vision-language prompt with explicit chain-of-thought reasoning. We instantiate this framework as \textbf{ShelfOOSVLM}, applying it to OOS prediction. Our main contributions are as follows:

\begin{figure*}
    \centering
    \includegraphics[width=0.76\linewidth]{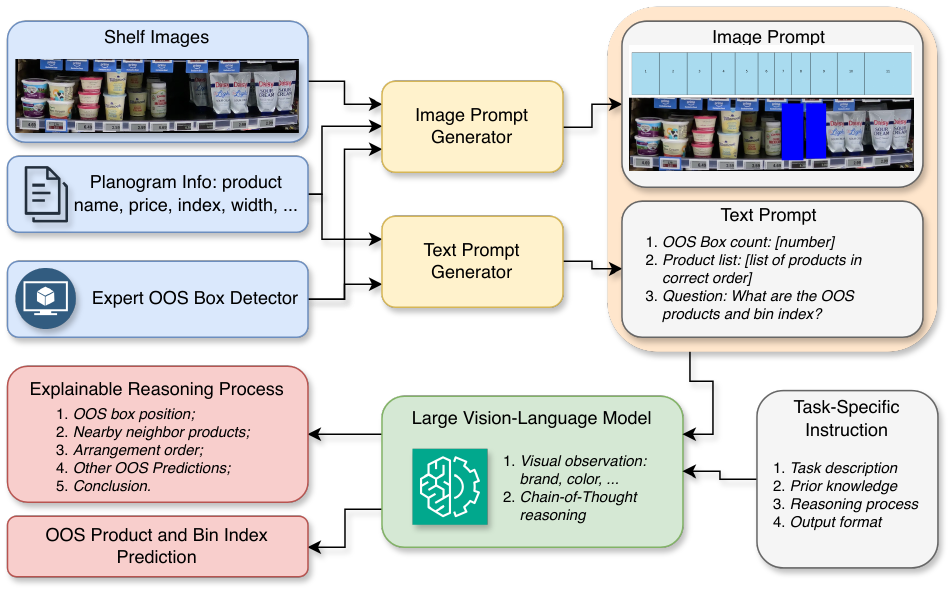}
    \caption{\textbf{ShelfOOSVLM framework.} A structured multi-modal prompting framework that composes shelf imagery, planogram metadata, and expert OOS-detector outputs into a unified vision-language prompt. The VLM produces product- and bin-level OOS predictions through explicit chain-of-thought reasoning.}
    \label{fig:method}
    \vspace{-10pt}
\end{figure*}

\begin{itemize}
\item We propose a \textbf{structured multi-modal prompting framework} for zero-shot vision–language reasoning in complex retail scenes. The framework composes scene imagery, structured layout metadata (e.g., planogram grids and ordered product lists), and auxiliary detector outputs into a unified vision-language prompt that produces joint perception and reasoning with an explainable chain of thought, replacing cascaded detection–recognition–rule pipelines with a single VLM call.
\item We instantiate the framework as \textbf{ShelfOOSVLM} on Out-of-Stock prediction as a case study, formalizing OOS prediction as a multi-modal reasoning task that jointly identifies missing products and their bin indices from shelf imagery and planogram information. We distinguish it from the related but distinct tasks of OOS detection (empty-region localization) and planogram compliance (presence verification), and define product- and bin-level evaluation protocols that decouple visual localization from semantic identification.
\item We benchmark ShelfOOSVLM against representative zero-shot pipelines (SAM-CLIP, SAM-DINOv3, YOLOv11-CLIP), demonstrating substantial gains in product- and bin-level precision and recall, and we quantify the influence of prompt-design choices (OOS mask format, planogram representation, catalog imagery) and robustness under detector noise, shelf-crop perturbations, and degraded image quality.
\end{itemize}

\section{Related Works}
\noindent\textbf{Computer vision for shelf analytics.}  
Recent shelf-analytics methods achieve strong product identification on benchmark datasets~\cite{melek2024datasets, wei2020deep, app13052871}, typically via a detection–recognition pipeline~\cite{varol2015toward, pietrini2024shelf, geng2018fine, goldman2019precise, cai2021rethinking, george2014recognizing} that localizes products and matches them against a reference database, supported by benchmarks such as SKU-110k~\cite{goldman2019precise}, Locount~\cite{cai2021rethinking}, and Unitail-Det~\cite{chen2022unitail}. These methods require up-to-date catalog imagery and frequent retraining as products change. Zero-shot cross-modality approaches address this by combining segmentation or detection models (e.g., SAM~\cite{kirillov2023segment}, YOLOv11~\cite{khanam2024yolov11} trained on SKU-110k~\cite{goldman2019precise}) with vision–language encoders (e.g., CLIP~\cite{radford2021learning}, DINOv3~\cite{simeoni2025dinov3}) for image-to-text or image-to-catalog matching~\cite{tur2024exploring, srivastava2023retailklip}, but still struggle with fine-grained identification, partial visibility, and structured planogram integration, motivating VLM-based methods.

\noindent\textbf{Planogram compliance and OOS detection.} The closest related tasks are \textit{planogram compliance checking}~\cite{tonioni2017product, liu2016planogram, yucel2024planogram}, which verifies whether on-shelf arrangement matches a reference but does not identify which products are missing, and \textit{OOS detection}~\cite{rosado2016supervised, chen2019out, de2023autonomous}, which localizes empty regions without leveraging planogram information. In contrast, \textit{OOS prediction} integrates visual cues with planogram knowledge to identify the missing products themselves, requiring multi-modal reasoning over visual scenes and structured metadata.

\begin{figure}
    \centering
    \includegraphics[width=0.86\linewidth]{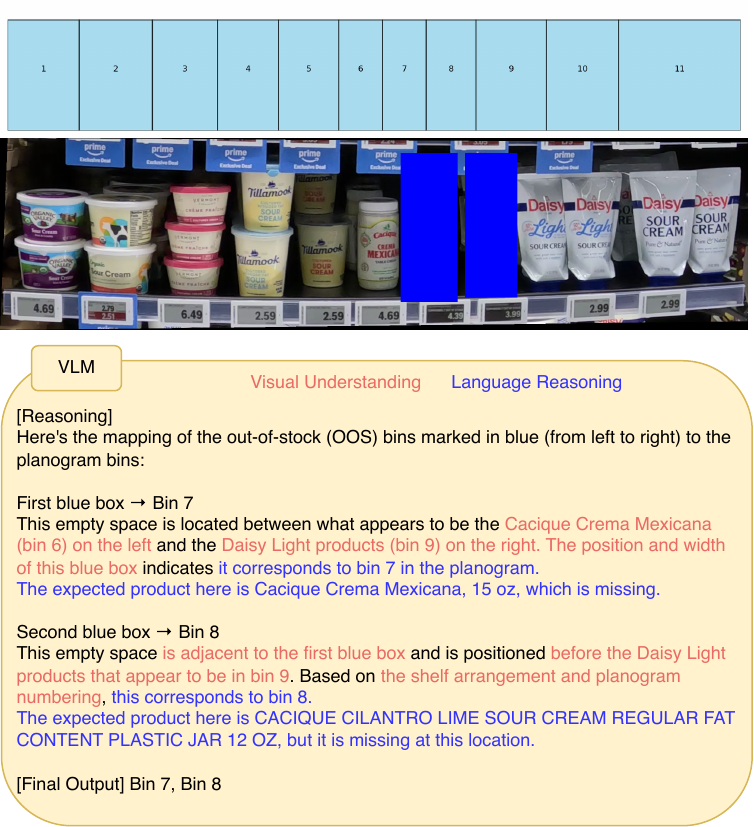}
    \caption{\textbf{Examples of ShelfOOSVLM reasoning process.} Our method enforces a chain-of-thought reasoning process, which involves visual understanding and language reasoning parts.}
    \label{fig:reasoning}
    \vspace{-15pt}
\end{figure}

\begin{table*}[h]
    \centering
        \caption{\textbf{Comparison of OOS prediction configurations.}}
    \label{compare}
    \resizebox{\linewidth}{!}{
    \begin{tabular}{lccccc}
        \toprule
        Configurations & Bin-level Prediction & Planogram Grid & OOS Detector & Task-Specific Instruction \\ 
        \midrule
        ShelfOOSVLM & \cmark & \cmark & \cmark & Analyze nearby products and overall positioning for OOS boxes \\
        ShelfOOSVLM-GPI & \xmark & \xmark & \xmark & Identify on-shelf products given the product list \\
        ShelfOOSVLM-GPI-Bin & \cmark & \xmark & \xmark & Divide shelf into bins and verify product in each bin \\
        \bottomrule
    \end{tabular}}
    \vspace{-10pt}
\end{table*}

\noindent\textbf{Large Vision–Language and Language Models in Retail.}  
Although VLMs have been widely evaluated on general-purpose \textit{Visual Question Answering} benchmarks~\cite{duan2024vlmevalkit, yue2024mmmu}, few benchmarks address retail-specific scenarios. Recent works have explored Large Language Models (LLMs) for retail tasks such as query–product association~\cite{chen2024relation} and product recommendation~\cite{wang2024smart}, but these operate on text-only inputs. To our knowledge, the structured multi-modal use of VLMs for visual retail-scene reasoning—integrating cluttered shelf imagery with structured layout metadata such as planograms—remains underexplored.

\noindent\textbf{Visual and multi-modal prompting of vision–language models.}
A growing line of work explores how to elicit fine-grained reasoning from VLMs through prompt design. Visual prompting methods overlay marks on images to direct VLM attention: Set-of-Mark prompting~\cite{yang2023set} adds numbered region marks to support referential reasoning, and RedCircle~\cite{shtedritski2023does} uses simple visual cues to ground regions of interest. Region-aware VLMs~\cite{guo2024regiongpt, cheng2024spatialrgpt} extend this with explicit region embeddings or coordinate-aware training. Compositional approaches such as Visual Programming~\cite{gupta2023visual} decompose visual queries into modular sub-programs executed across multiple model calls. Chain-of-thought prompting~\cite{wei2022chain} has likewise been adapted to multi-modal settings~\cite{shao2024visual} to support step-by-step visual reasoning. In contrast, our framework composes multiple structured signals, including region masks, ordered layout metadata, and auxiliary detector outputs, into a single vision-language prompt for zero-shot reasoning over retail scenes.

\section{Methodology}
\subsection{ShelfOOSVLM Overview}
Our framework (Fig.~\ref{fig:method}) implements \textbf{structured multi-modal prompting} for zero-shot vision–language reasoning over complex retail scenes, instantiated for the Out-of-Stock (OOS) prediction case study. It composes three input modalities—shelf imagery, planogram metadata, and auxiliary detector outputs—into a unified prompt evaluated in a single VLM call. A \textbf{planogram} is tabular metadata that encodes prior product information such as product names, prices, approximate widths, and arrangement order. We define a \textbf{shelf image} as corresponding to a single row of products, while a \textbf{rack image} refers to multiple rows of products organized together. We denote the shelf image as $I_\textrm{s}$ with height $H$ and width $W$, the planogram data as $T_\textrm{p}$, and the auxiliary model outputs as $P_\textrm{exp}$. The overall reasoning process can be formalized as:
\begin{equation}
 \begin{aligned}
    T_\textrm{output} = \textrm{VLM}\big( 
        & T_\textrm{task}, F_\textrm{image}(I_\textrm{s}, T_\textrm{p}, P_\textrm{exp}), \\
        & F_\textrm{text}(T_\textrm{p}, P_\textrm{exp}) 
    \big),
\end{aligned}
\end{equation}
where $T_\textrm{output}$ denotes the output of the Vision–Language Model (VLM), and $T_\textrm{task}$ denotes the task-specific instruction. $F_\textrm{image}$ and $F_\textrm{text}$ represent the preprocessing and integration of the shelf image $I_\textrm{s}$ and planogram $T_\textrm{p}$ with the auxiliary outputs $P_\textrm{exp}$ for the image and text input prompts, respectively.

\noindent\textbf{Image Prompt Design.}  
The image prompt is a single composited image that combines the following elements:
\begin{itemize}
    \item \textbf{Shelf images:} Shelf imagery that indicates current product availability and placement; price tags remain visible in these images.
    \item \textbf{Planogram grid:} Positioned above the shelf images, this grid is generated according to the planogram layout. Grid widths are scaled to match the planogram specifications, and each bin is labeled with its corresponding index. Optional catalog images are displayed within the grid cells.
    \item \textbf{OOS object localization:} Filled bounding boxes predicted by the expert OOS detector are overlaid on the images to indicate the locations of predicted OOS regions.
\end{itemize}

\noindent\textbf{Text Prompt Design.}  
Our text prompt (Supplementary Sec.~\ref{text_prompt}) consists of the following components:
\begin{itemize}
    \item \textbf{Task-specific instruction} $T_\textrm{task}$ \textbf{:} Defines the required input components, instructs the model to perform OOS prediction, requests an explainable reasoning process, and constrains the output format.
    \item \textbf{Planogram text:} Lists product names and their arrangement order for the target shelf.
    \item \textbf{OOS object information:} Integrates outputs from auxiliary models—primarily the expert OOS box detector—which provide estimated counts and locations of out-of-stock items.
\end{itemize}

\subsection{Chain-of-Thought Reasoning with Structured Prompt}
We adopt Chain-of-Thought (CoT) reasoning~\cite{wei2022chain} in the task instruction to elicit explicit reasoning steps from the VLM. Beyond improving reasoning performance~\cite{wei2022chain}, CoT also structures the output into visual perception and language-based inference steps for interpretability. Concretely, the OOS reasoning can be understood in two parts (Fig.~\ref{fig:reasoning}):
\begin{itemize}
\item \textbf{Visual understanding:} Identify and interpret product appearance, color, layout, and OOS boxes using the shelf image together with planogram and detector priors.
\item \textbf{Language reasoning:} Given the visual understanding and planogram information, perform language-based inference to determine which products or bins are OOS.
\end{itemize}
This structure makes it easier to diagnose failures by attributing them to either the visual (perception/localization) part or the language (reasoning/decision) part.

\subsection{Global Product Identification (GPI) for OOS Prediction}
Our framework supports OOS prediction through Global Product Identification (GPI) alone, which first recognizes all products on the shelf and then flags undetected items as OOS. We evaluate two GPI configurations with VLM:
\begin{enumerate}
\item \textbf{ShelfOOSVLM-GPI:} The VLM identifies which products are present on the shelf without requiring counts or precise ordering.
\item \textbf{ShelfOOSVLM-GPI-Bin:} The VLM reasons at the bin level, verifying whether the specific product assigned to each bin is present or not.
\end{enumerate}
Table~\ref{compare} summarizes the differences between these GPI configurations and our proposed configuration with global and local product identification (\textbf{ShelfOOSVLM}). 

We also implement detection-recognition baselines, including SAM-CLIP-OOS, SAM-DINOv3-OOS, YOLOv11-CLIP-OOS, aligned with the GPI paradigm, using SAM 2.1~\cite{ravi2024sam} or YOLOv11~\cite{khanam2024yolov11} for product detection and CLIP with ViT-L/14~\cite{schuhmann2022laionb} or DINOv3~\cite{simeoni2025dinov3} for recognition.

\section{Experiment Setup}

\subsection{Dataset and Baselines}
We self-collected the \textbf{ShelfOOS} dataset for evaluating structured multi-modal prompting in complex retail scenes, with Out-of-Stock prediction as the case study, since public retail benchmarks~\cite{goldman2019precise, cai2021rethinking, chen2022unitail} lack planograms and OOS labels. The dataset consists of shelf imagery captured in a US grocery store using a consumer-grade camera, with annotations for individual shelf crops, Out-of-Stock (OOS) boxes with bin numbers, and their coordinates. Planograms are the store's operational planograms, designed digitally in advance and independent of the collected images. To focus on product identification and OOS reasoning, we assume shelf crop coordinates are provided by an expert shelf-segmentation model and OOS box coordinates by an expert OOS detector; in our experiments we use the annotated coordinates directly, so the main results assume accurate localization, and we evaluate robustness to detector errors in Sec.~\ref{sec:robust}.

\begin{figure}
    \centering
    \includegraphics[width=\linewidth]{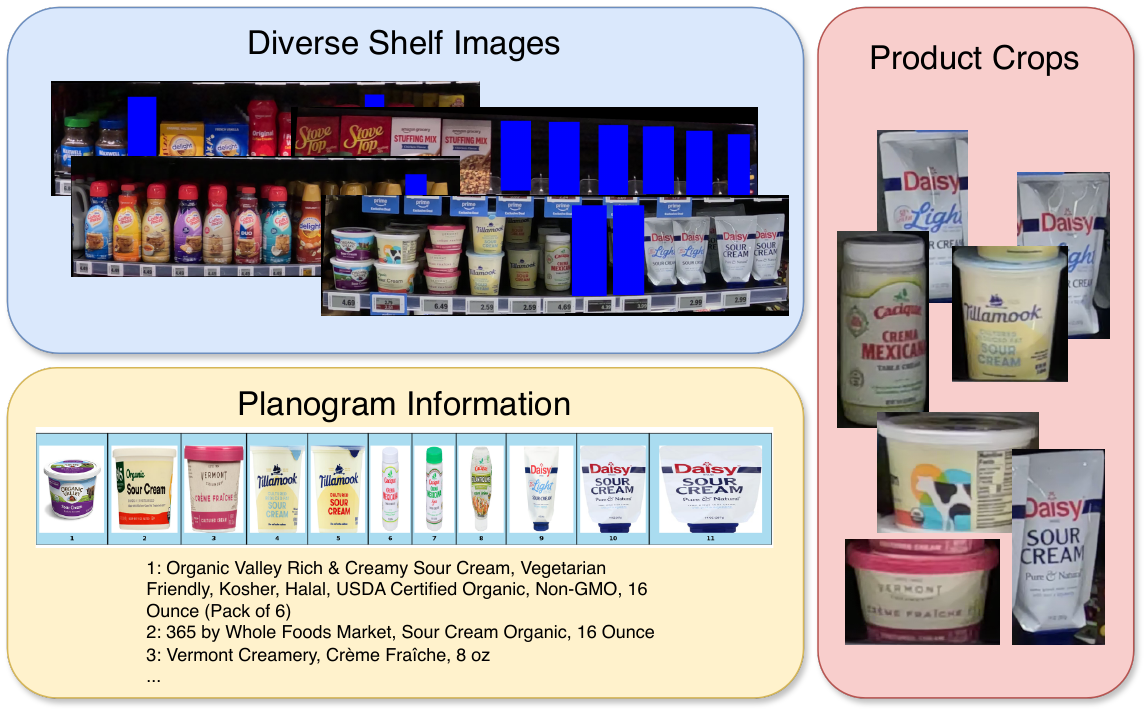}
    \caption{\textbf{ShelfOOS dataset.} Self-collected dataset of 65 rack images and 383 shelf images with 637 labeled OOS instances across 3,164 unique products, along with planogram metadata and individual product crops used by detection–recognition baselines.}
    \label{fig:dataset}
    \vspace{-10pt}
\end{figure}

The ShelfOOS dataset comprises 65 rack images containing 383 shelf images, among which 242 include OOS instances. In total, the associated planograms for these racks account for 3,897 product instances (3,164 unique products), with 637 OOS instances labeled. Shelf-level OOS prediction experiments are conducted on shelves containing OOS products, because ShelfOOSVLM is only invoked when the OOS detector reports an OOS region. For SAM-CLIP-OOS and SAM-DINOv3-OOS, we use SAM 2.1~\cite{ravi2024sam} to segment the shelf images and apply a rule-based system combined with manual filtering to extract cropped individual product images for image-to-text or image-to-catalog matching. In total, we collect 3,689 product images with product name annotations, where some images may overlap (e.g., for stacked products). For YOLOv11-CLIP-OOS, we employ YOLOv11-medium~\cite{khanam2024yolov11} trained on the SKU-110K dataset~\cite{goldman2019precise} to detect products in rack images resized to 640 × 384 pixels (while product identification is performed at the original resolution), retaining only predictions with confidence scores $\geq$ 0.5, resulting in a total of 3,292 product images.

We do not include geometric or sequence-based baselines that assign OOS boxes to bins via cumulative facing widths or facing order. Although they use the same inputs as ShelfOOSVLM, they require an accurate shelf crop, known product widths, and a fixed layout, whereas a small horizontal crop shift moves every OOS box relative to the bins, planogram widths are only approximate, and layouts change in practice (e.g., stacked products). In contrast, ShelfOOSVLM is nearly insensitive to grid widths (Fig.~\ref{planogram2}) and still reaches an F1 of 0.84 under horizontal crop perturbations of up to 30\% (Fig.~\ref{offset}).

\subsection{Metrics}
We evaluate precision, recall, and F1 scores at both the product and bin levels. 
A product is considered in stock if at least one instance remains on the shelf. 
At the bin level, a bin is classified as OOS when its expected product is missing. 
Bin-level ablation and robustness results are provided in the supplementary material. 
For the detection-recognition methods, we report results using a threshold~$\alpha$ applied to the cosine similarity between CLIP or DINOv3 embeddings, ensuring that the precision $P@\alpha$ exceeds the target precision values.

\subsection{Implementation Details}
For ShelfOOSVLM, we employ Claude 3.7 Sonnet~\cite{anthropic2025claude37} as our VLM. We set a maximum of 2{,}000 output tokens, temperature to 1.0, and top-p to 0.999. Extended thinking is disabled to ensure consistent response formatting. Inference takes approximately 10 seconds per request, slower than lightweight pipelines such as YOLOv11-CLIP. Each configuration is run once, and the prompt was iterated on a few ShelfOOS shelves without a separate development split. Further details on prompt design are provided in the supplementary material.

\section{Results}
\subsection{Comparison with Baselines}
Table~\ref{baseline} presents a comparison between our methods and the baselines. The detection-recognition baselines do not natively support bin-level prediction, as they operate on product crops without spatially indexed bin references; we therefore report bin-level results only for the bin-aware methods. We apply thresholds~$\alpha$ to maintain precision levels above 0.95, 0.75, and 0.5. We observe that the detection-recognition methods experience a significant drop in recall when the precision requirement exceeds 0.95 and 0.75. In contrast, ShelfOOSVLM, which leverages the strong reasoning capabilities of the VLM and expert OOS box results, consistently achieves high performance—with both precision and recall exceeding 0.95—highlighting its advantage over traditional detection–recognition pipelines in zero-shot settings.

Among our variants, the full ShelfOOSVLM achieves the best overall performance, outperforming the GPI-only configurations. This suggests that relying solely on global product identification limits OOS prediction accuracy: ShelfOOSVLM benefits from combining global and local product identification with OOS-detector outputs and planogram information, demonstrating the VLM's ability to fuse multi-modal data for complex OOS reasoning. ShelfOOSVLM-GPI and ShelfOOSVLM-GPI-Bin yield comparable precision and recall, though the latter additionally supports bin-level prediction. For a fair comparison, detection–recognition baselines should be compared with ShelfOOSVLM-GPI, since neither receives OOS boxes. ShelfOOSVLM-GPI still achieves 0.827 precision and 0.816 recall, whereas no baseline exceeds 0.203 recall at a precision of 0.75 or higher.

\begin{table*}[h]
\centering
\caption{\textbf{Comparison of product-level and bin-level OOS prediction performance.}
SAM-CLIP-OOS~\cite{ravi2024sam,radford2021learning,schuhmann2022laionb}, YOLOv11-CLIP-OOS~\cite{khanam2024yolov11,radford2021learning,schuhmann2022laionb}, and SAM-DINOv3-OOS~\cite{ravi2024sam, simeoni2025dinov3}
use a suffix to indicate that product crops are matched with planogram
catalog images (\textit{catalog}) or product names (\textit{text}). DINOv3 variants are denoted as DINOv3/\{Model Architecture\}/\{Model Size-Patch Size\}.}
\resizebox{0.7\linewidth}{!}{
\begin{tabular}{lcccccc}
    \toprule
    \multirow{2}{*}{Methods} & \multicolumn{3}{c}{Product-level} & \multicolumn{3}{c}{Bin-level} \\
    \cmidrule(lr){2-4} \cmidrule(lr){5-7}
      & Precision & Recall & F1 Score & Precision & Recall & F1 Score \\
    \midrule
    SAM-CLIP-OOS-\textit{catalog} ($P@\alpha>=0.95$) & 0.957 & 0.081  & 0.149 & - & -  & -  \\
    SAM-CLIP-OOS-\textit{catalog} ($P@\alpha>=0.75$) & 0.750 & 0.121  & 0.208 & - & -  & -  \\
    SAM-CLIP-OOS-\textit{catalog} ($P@\alpha>=0.50$) & 0.500 & 0.557 & 0.527 & - & -  & -  \\
    SAM-CLIP-OOS-\textit{text} ($P@\alpha>=0.95$) & 0.958 & 0.084 & 0.155  & - & -  & -  \\
    SAM-CLIP-OOS-\textit{text} ($P@\alpha>=0.75$) & 0.754  & 0.169  & 0.275  & - & -  & -  \\
    SAM-CLIP-OOS-\textit{text} ($P@\alpha>=0.50$) & 0.500  & 0.619 &  0.553 & - & -  & -  \\
    \midrule
    YOLOv11-CLIP-OOS-\textit{catalog} ($P@\alpha>=0.95$) & 1.000 & 0.000 & 0.000  & - & -  & -  \\
    YOLOv11-CLIP-OOS-\textit{catalog} ($P@\alpha>=0.75$) & 0.750  & 0.088 & 0.157 & - & -  & -  \\
    YOLOv11-CLIP-OOS-\textit{catalog} ($P@\alpha>=0.50$) & 0.500 & 0.517 & 0.508 & - & -  & -  \\
    YOLOv11-CLIP-OOS-\textit{text} ($P@\alpha>=0.95$) & 1.000 & 0.000 & 0.000  & - & -  & -  \\
    YOLOv11-CLIP-OOS-\textit{text} ($P@\alpha>=0.75$) & 0.750 & 0.143 & 0.240   & - & -  & -  \\
    YOLOv11-CLIP-OOS-\textit{text} ($P@\alpha>=0.50$) & 0.500  & 0.581 & 0.537   & - & -  & -  \\
    \midrule
    SAM-DINOv3/ViT/B16-OOS-\textit{catalog} ($P@\alpha>=0.95$) & 0.979  & 0.084 &  0.155 & - & -  & -  \\
    SAM-DINOv3/ViT/B16-OOS-\textit{catalog} ($P@\alpha>=0.75$) & 0.750  & 0.203 &  0.320 & - & -  & -  \\
    SAM-DINOv3/ViT/B16-OOS-\textit{catalog} ($P@\alpha>=0.50$) & 0.500  & 0.553 &  0.525 & - & -  & -  \\
    \midrule
    ShelfOOSVLM-GPI (ours) &  0.827 & 0.816 & 0.821 & - & - & - \\
    ShelfOOSVLM-GPI-Bin (ours) & 0.809 &	0.838 & 0.823 & 0.783 & 0.837 & 0.809 \\
    \textbf{ShelfOOSVLM (ours)} & \textbf{0.968} & \textbf{0.968} & \textbf{0.968} & \textbf{0.957} & \textbf{0.967} & \textbf{0.962} \\
    \bottomrule
\end{tabular}
}
\label{baseline}
\end{table*}

\begin{figure*}[]
\centering
\begin{subfigure}[b]{0.44\textwidth}
    \includegraphics[width=\textwidth]{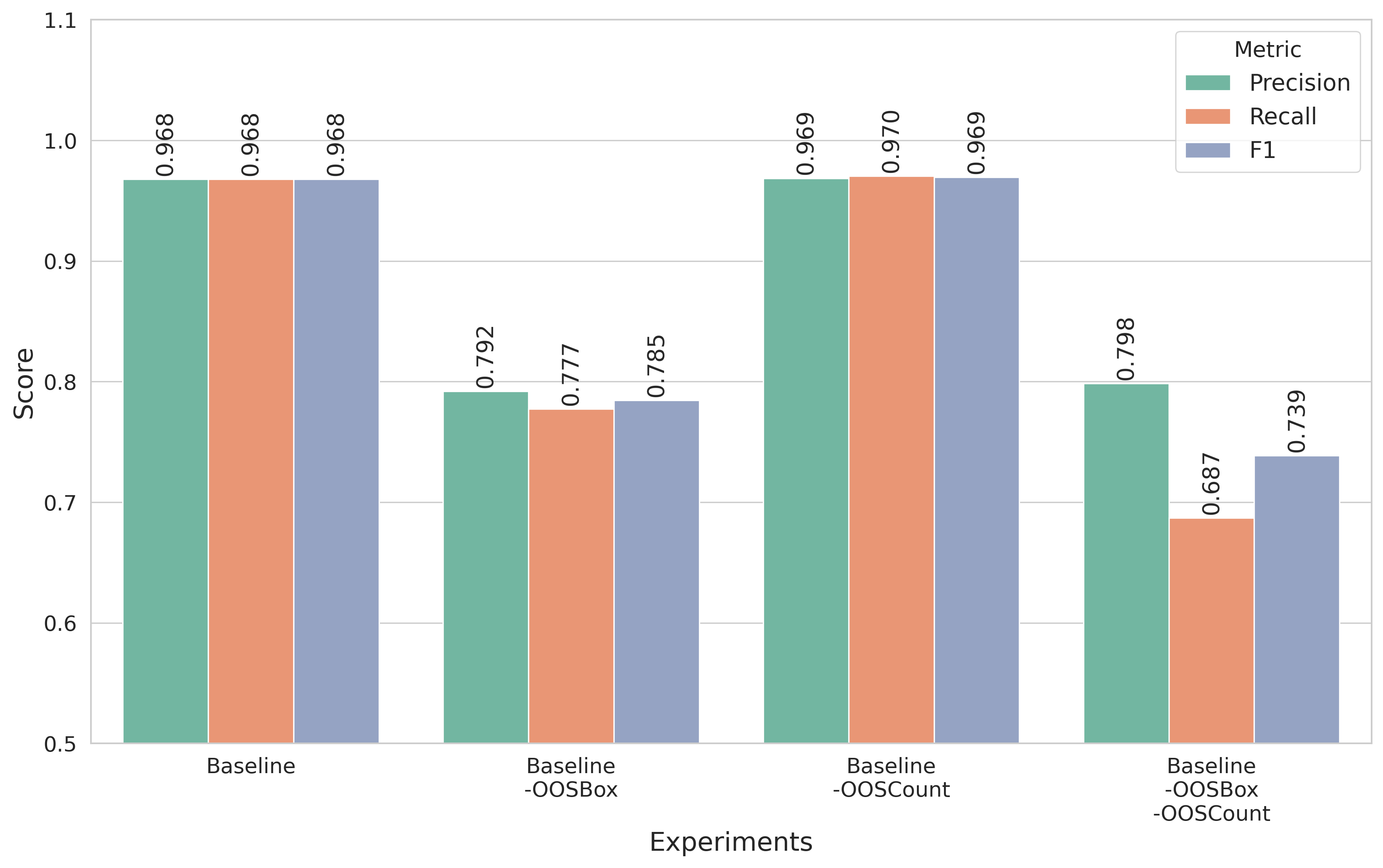}
    \caption{OOS box information removing experiments}
    \label{box1}
\end{subfigure}
\begin{subfigure}[b]{0.44\textwidth}
    \includegraphics[width=\textwidth]{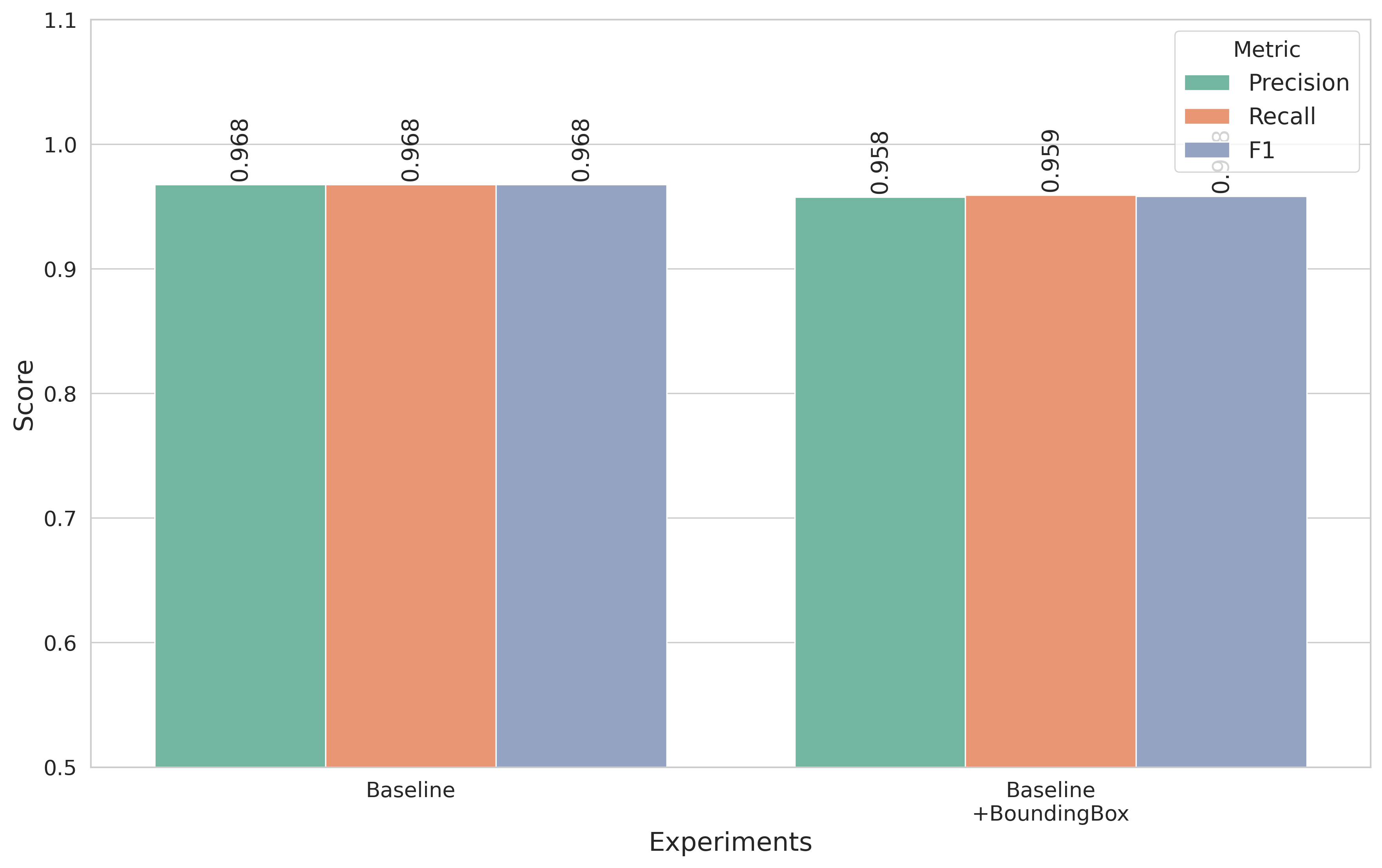}
    \caption{OOS box format experiments}
    \label{box2}
\end{subfigure}
\begin{subfigure}[b]{0.44\textwidth}
    \includegraphics[width=\textwidth]{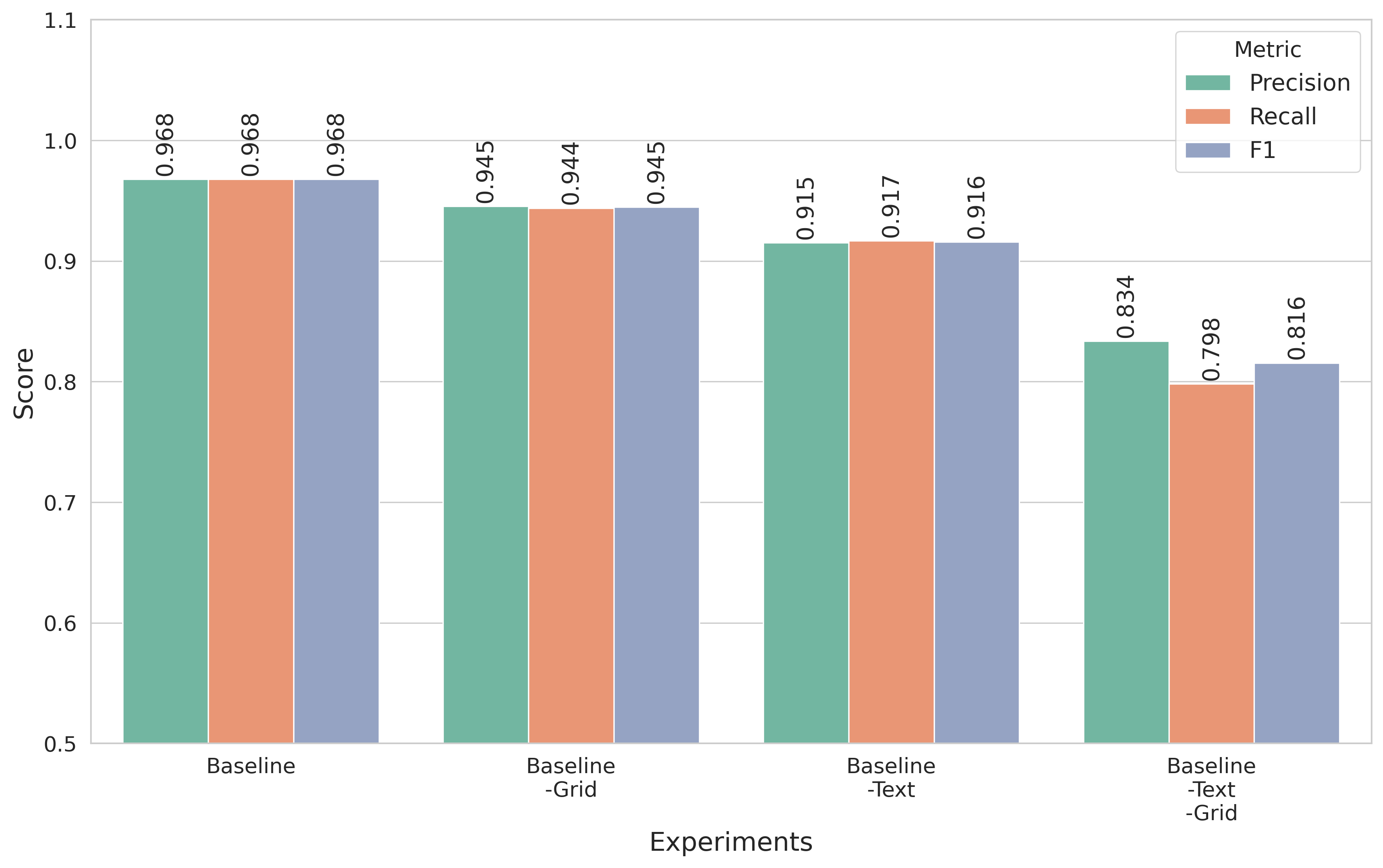}
    \caption{Planogram information removing experiments}
    \label{planogram1}
\end{subfigure}
\begin{subfigure}[b]{0.44\textwidth}
    \includegraphics[width=\textwidth]{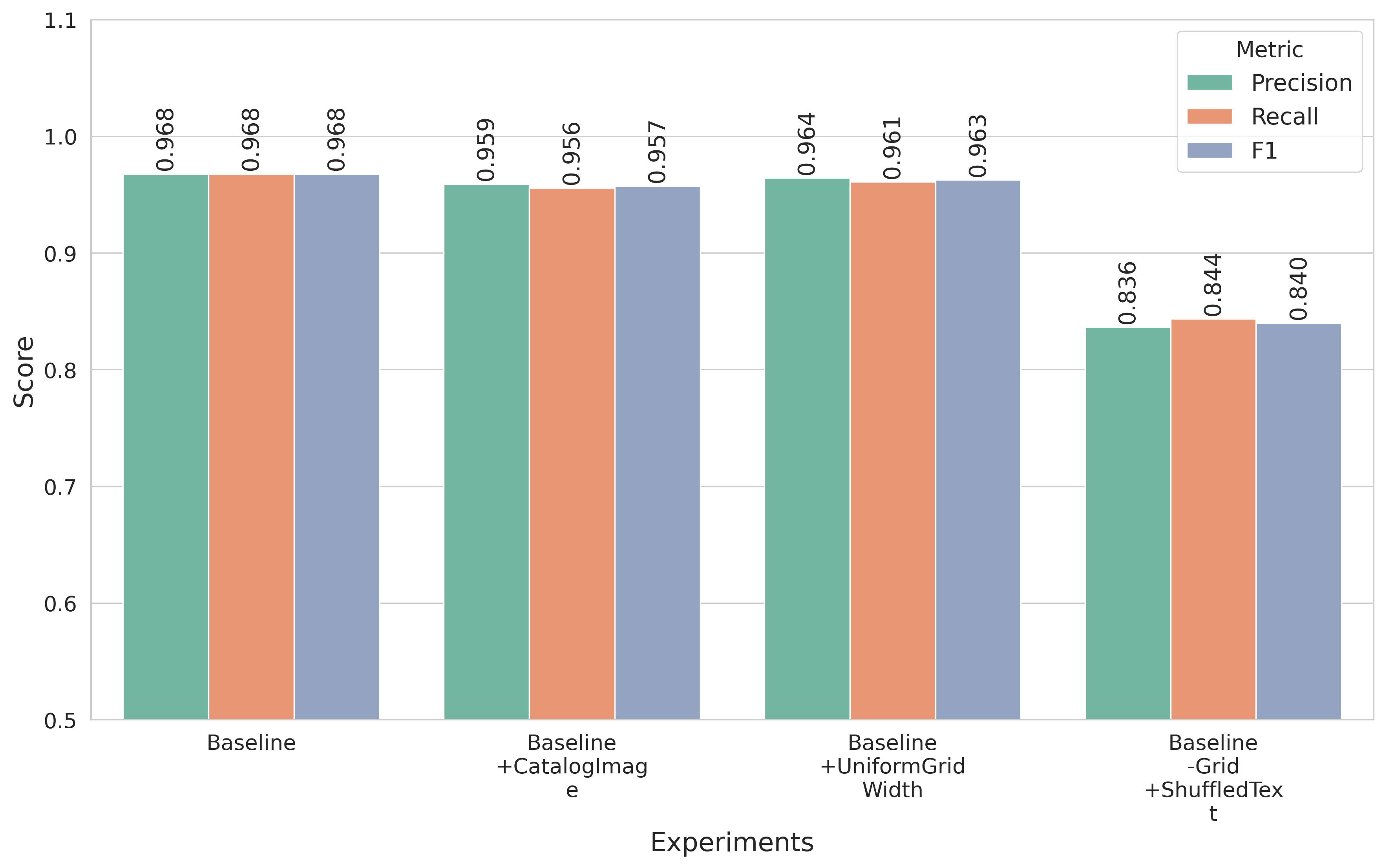}
    \caption{Planogram format experiments}
    \label{planogram2}
\end{subfigure}
    \caption{\textbf{Product-level ablation study.} These experiments evaluate how changes to the input prompt affect OOS prediction performance. In the experiment names, “–” indicates that specific information is removed, while “+” indicates that information is added or replaced.}
    \label{ablation}
\vspace{-10pt}
\end{figure*}

\subsection{Ablation Study}
To better understand the contribution of different prompt components, we conduct an ablation study by systematically removing or altering elements from the input prompt, as illustrated in Fig.~\ref{ablation}.

\noindent\textbf{OOS Box Information and Format:} As shown in Fig.~\ref{box1}, removing the OOSBox (filled boxes in the images) causes a marked drop in prediction accuracy. In contrast, removing only the OOSCount (the textual count of OOS objects) has little effect, likely because the VLM can infer this information directly from the OOSBox. However, when both the OOSBox and OOSCount are removed, performance drops further, highlighting the importance of box information.

In Fig.~\ref{box2}, we further compare bounding boxes with our default filled-box representation. The results demonstrate that filled boxes slightly outperform bounding boxes. Our analysis suggests that, when bounding boxes are used, nearby products remain visible within the framed region, causing the VLM to occasionally disregard the OOS mark. In contrast, filled boxes effectively mask the region, thereby reducing distraction and improving performance.  

\noindent\textbf{Planogram Information and Format:}  
Figure~\ref{planogram1} shows that removing either the planogram grids (visual representation of shelf layout) or the planogram text (product list) negatively impacts performance, confirming the importance of planogram information for OOS prediction. These elements provide crucial information about expected product brand, appearance, and product count, all of which support more accurate OOS prediction.  

Additional experiments in Fig.~\ref{planogram2} explore the effects of catalog images, grid width, and shuffled planogram text. Interestingly, incorporating catalog images does not improve performance; this may be due to distortions introduced during resizing to fit the grid or inconsistencies between outdated catalog entries and real shelf images, which confuse the VLM. We also find that using uniform grid widths only slightly reduces performance, suggesting that precise product width is not strictly necessary. Finally, shuffling planogram text results in a notable performance drop, emphasizing the importance of maintaining the correct product order in the planogram.

\subsection{Robustness Evaluation}\label{sec:robust}
We further evaluate the robustness of our framework under simulated OOS box detector errors, shelf crop perturbations, and degraded image quality.

\begin{figure*}[]
\centering
\begin{subfigure}[b]{0.42\textwidth}
    \includegraphics[width=\textwidth]{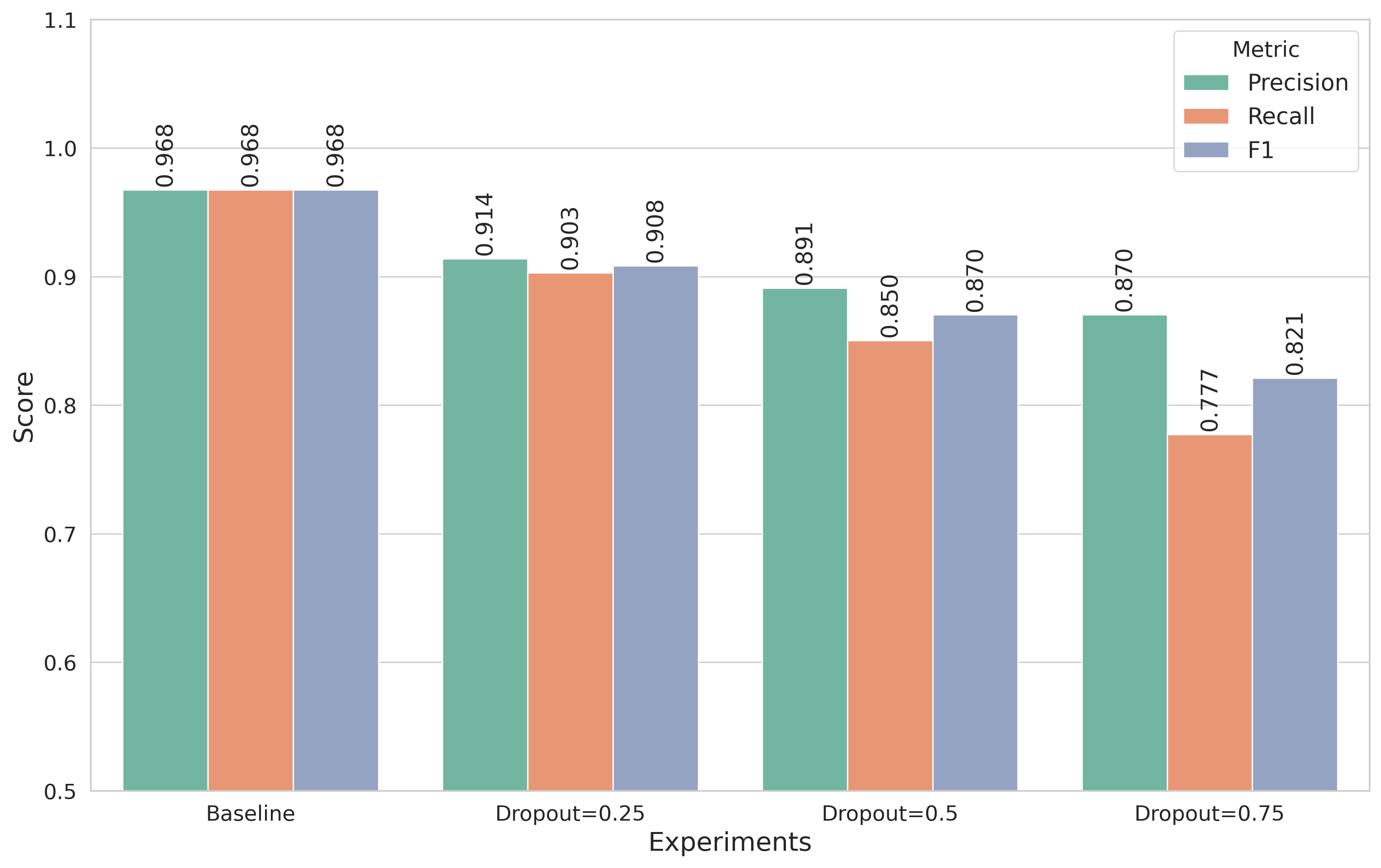}
    \caption{OOS box dropout experiments}
    \label{drop}
\end{subfigure}
\begin{subfigure}[b]{0.42\textwidth}
    \includegraphics[width=\textwidth]{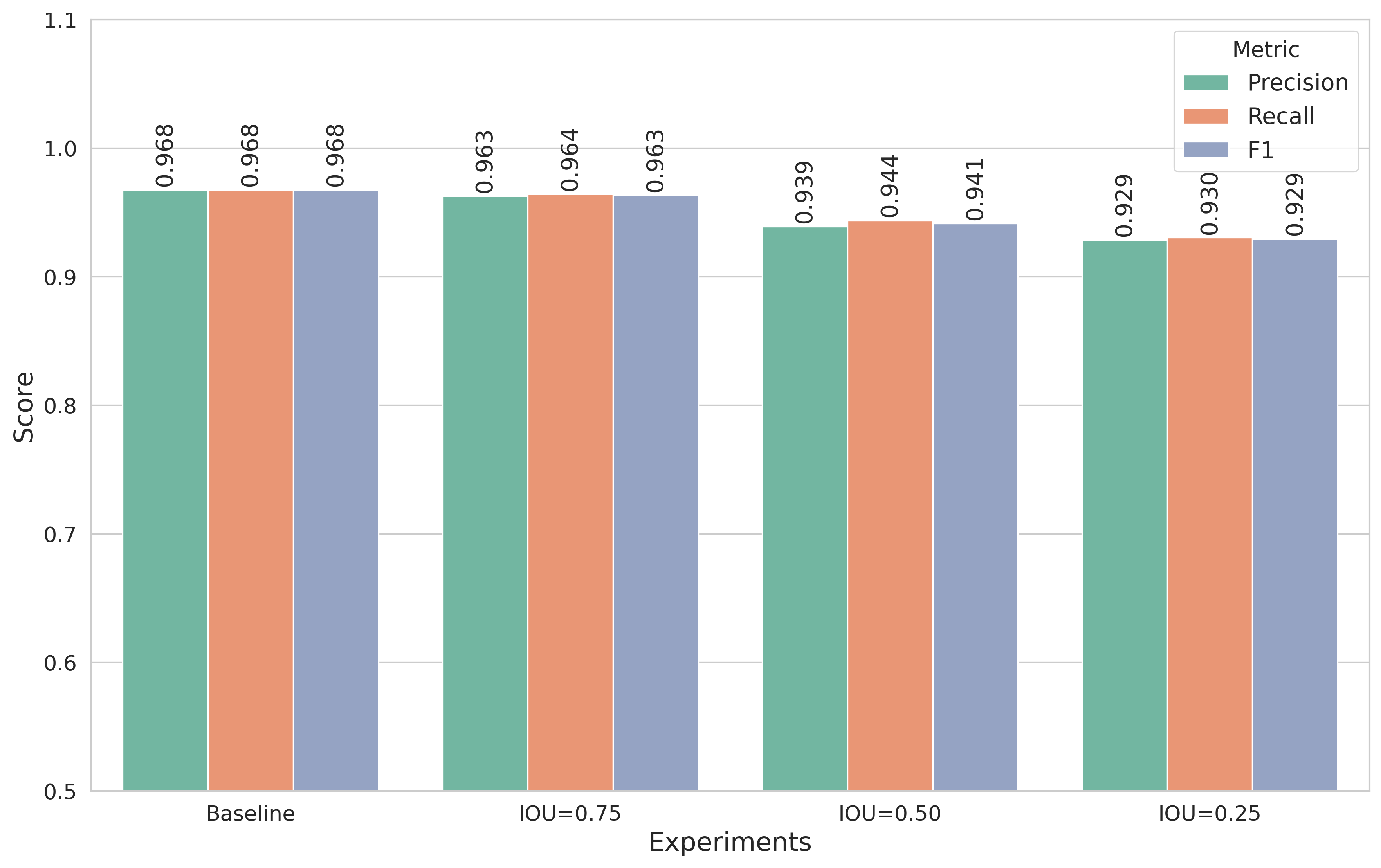}
    \caption{OOS box perturbation experiments}
    \label{oosoffset}
\end{subfigure}
\begin{subfigure}[b]{0.42\textwidth}
    \includegraphics[width=\textwidth]{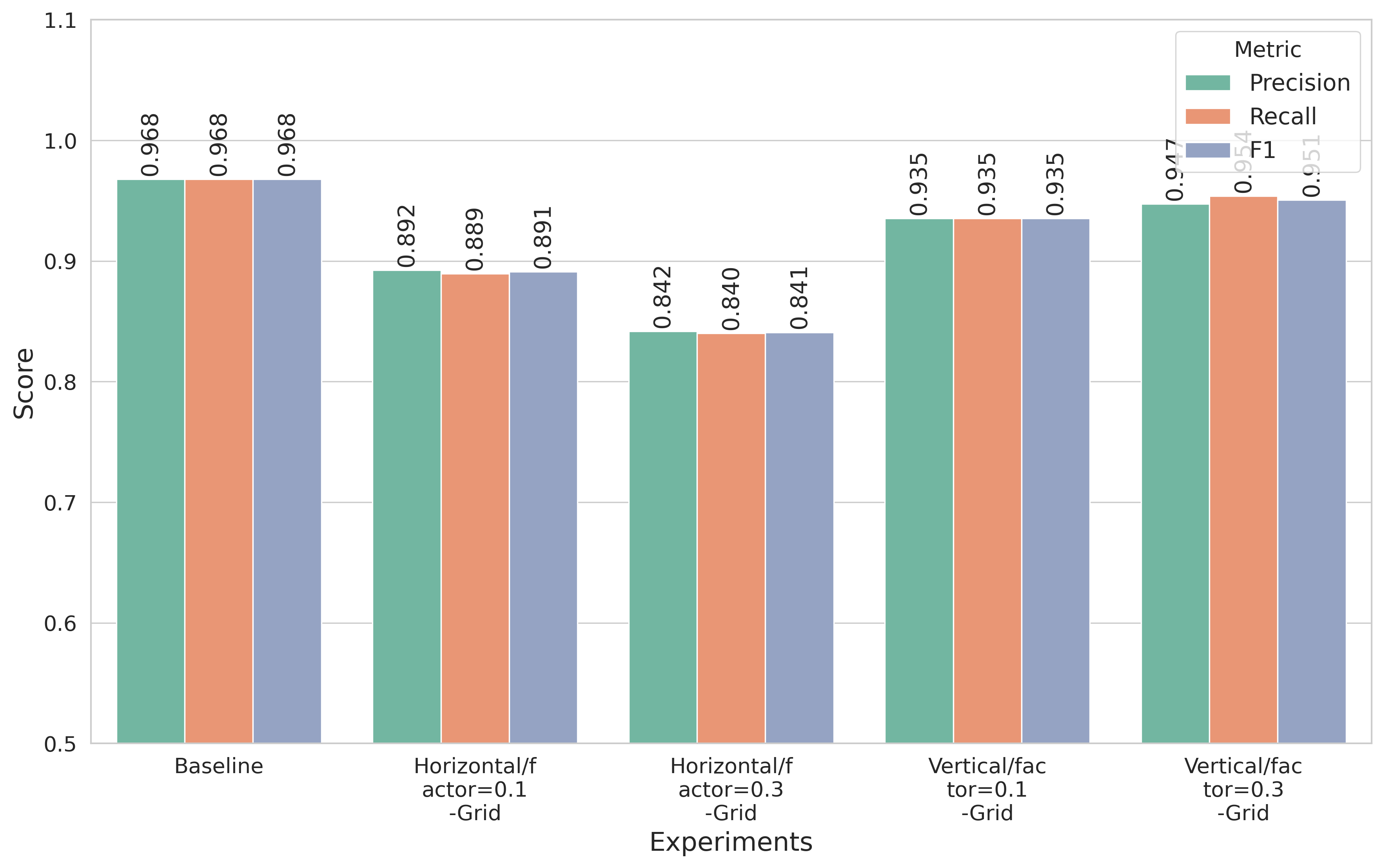}
    \caption{Shelf perturbation experiments}
    \label{offset}
\end{subfigure}
\begin{subfigure}[b]{0.42\textwidth}
    \includegraphics[width=\textwidth]{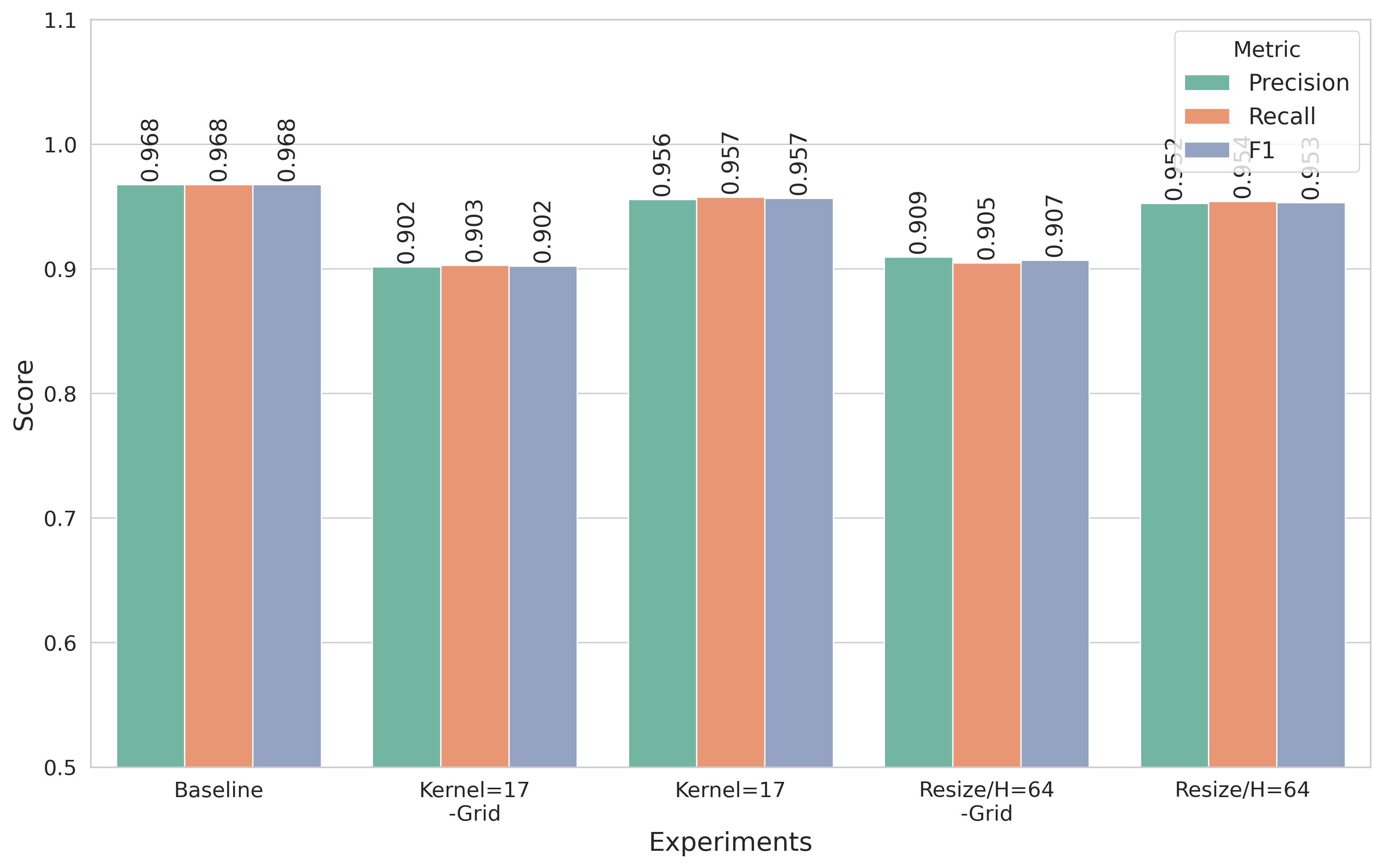} 
    \caption{Low image quality experiments}
    \label{low}
\end{subfigure}
    \caption{\textbf{Product-level robustness evaluation.} These experiments evaluate how different types of noise affect OOS prediction performance. In the experiment names, “–” indicates that specific information is removed.}
    \label{robust}
    \vspace{-15pt}
\end{figure*}

\noindent\textbf{OOS Box Detector Error:}  
In Fig.~\ref{drop}, we analyze the effect of randomly dropping OOS boxes with probabilities of 0.25, 0.5, and 0.75, while explicitly requiring the VLM to identify potential missing boxes. The results show that box dropout significantly degrades OOS prediction performance, particularly recall.  

In Fig.~\ref{oosoffset}, we present results from randomly perturbing the OOS boxes to simulate localization errors in the OOS detector. Specifically, we apply random shifts in size and position within the original OOS region to achieve IoU levels of 0.75, 0.5, and 0.25. The results show that performance remains robust at IoU = 0.75, with only slight degradation at IoU = 0.5 and 0.25, highlighting the robustness of ShelfOOSVLM to OOS box localization errors.

\begin{figure}
    \centering
    \includegraphics[width=0.62\linewidth, trim={8 46 7 61}, clip]{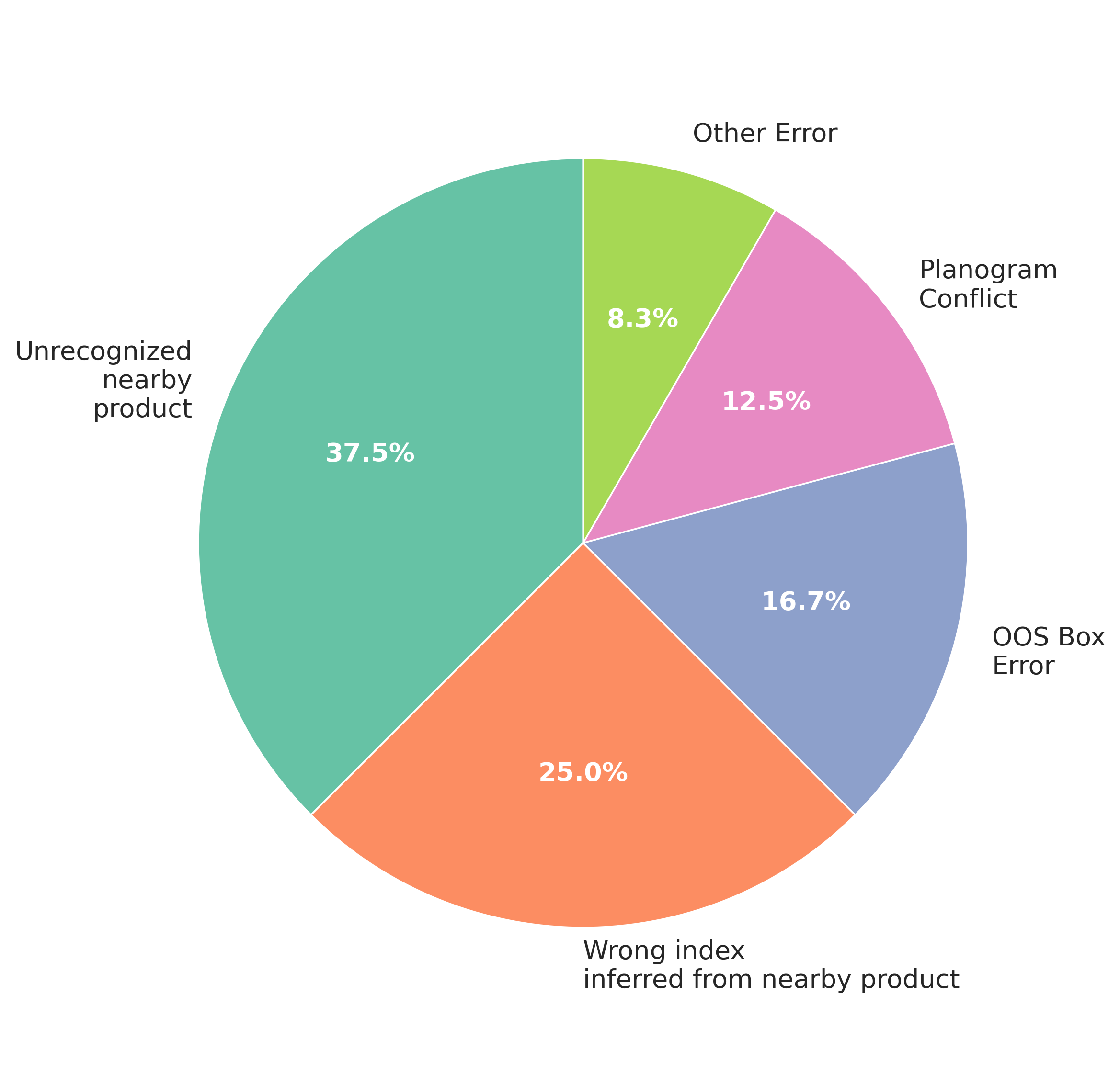}
    \vspace{-5pt}
    \caption{\textbf{ShelfOOSVLM bin-level failure case statistics.}}
    \label{failure}
    \vspace{-15pt}
\end{figure}

\noindent\textbf{Shelf Crop Perturbation:}  
Figure~\ref{offset} evaluates the impact of horizontal and vertical perturbations with factors of 0.1 and 0.3. Concretely, the four corners of the shelf crops are perturbed within the range \([-\text{factor} \times \text{width/height}, +\text{factor} \times \text{width/height}]\), while preserving edge direction to avoid significant distortion—resulting in crops that are only stretched or compressed horizontally or vertically. Planogram grids are removed in these experiments since they no longer align with the perturbed crops, while OOS boxes are kept fully included. The results indicate that horizontal perturbations have a stronger negative effect than vertical perturbations. Further analysis reveals that horizontal perturbations either reduce the visible portion of shelf products or expand to adjacent shelf regions, both of which misalign with the planogram information and hinder OOS prediction.  

\begin{figure}
\centering
    \includegraphics[width=\linewidth]{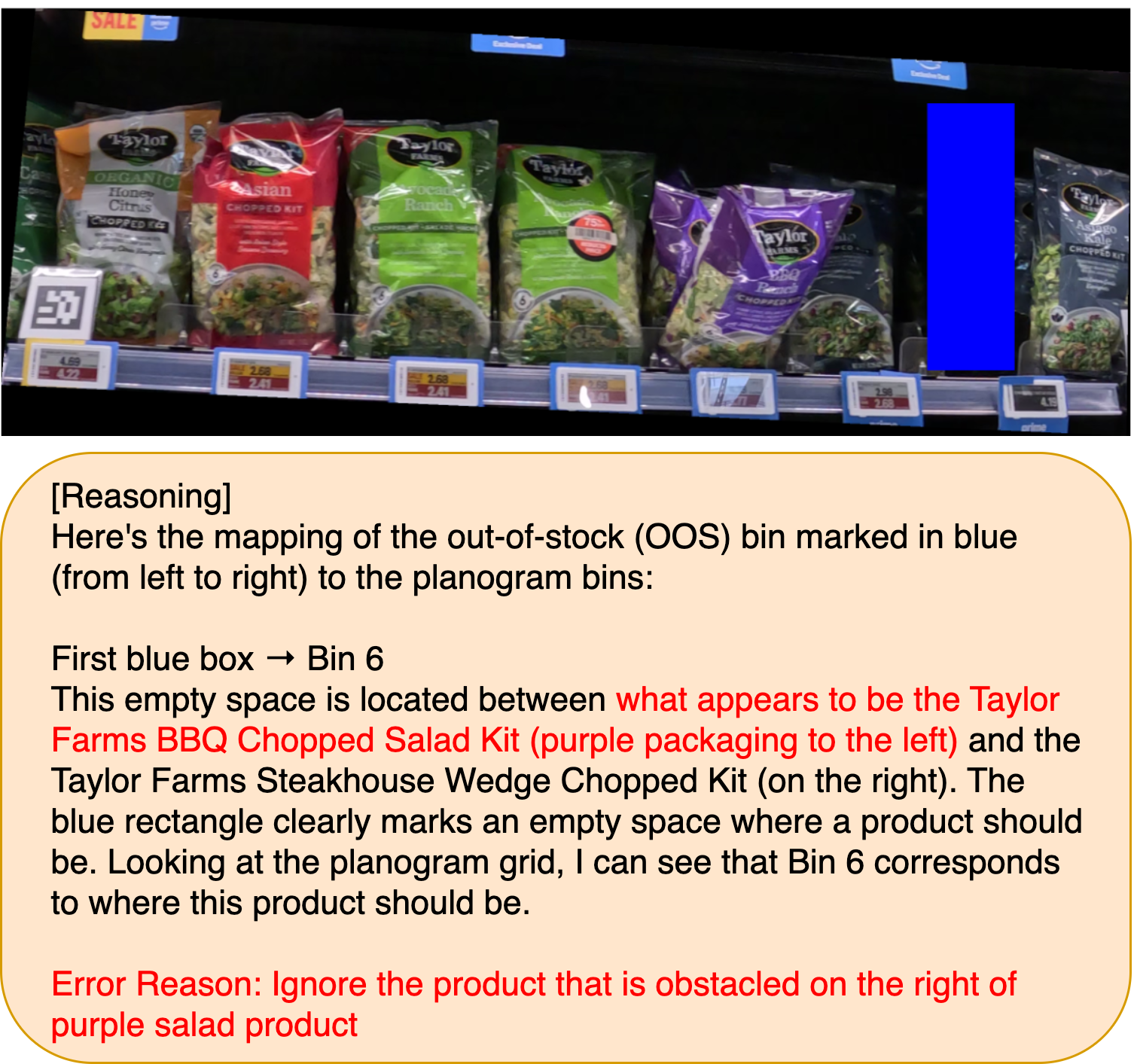}
    \caption{\textbf{Unrecognized nearby product.} This occurs when a nearby product is blocked or ambiguous, causing it to be skipped or misidentified.}
    \label{failure1}
    \vspace{-10pt}
\end{figure}

\noindent\textbf{Low Image Quality:}  
To simulate low-quality inputs, we apply Gaussian blur (kernel size = 17) and downsample images to a height of 64 px before resizing them back, introducing only resizing artifacts. Results in Fig.~\ref{low} show that OOS prediction performance degrades under low-quality images only when the planogram grid is removed. This suggests that under poor visual conditions, the planogram grid provides layout information that helps localize product bins and OOS regions, effectively compensating for the reduced visual clarity.

\subsection{Discussion}

\begin{table}
\centering
\caption{\textbf{Comparison of OOS prediction performance across shelf-level and rack-level images.}}
\label{rack}
\resizebox{\linewidth}{!}{
\begin{tabular}{lccc}
    \toprule
    \multirow{2}{*}{Configurations} & \multicolumn{3}{c}{Product-level} \\
    \cmidrule(lr){2-4} 
      & Precision & Recall & F1 Score\\
    \midrule
    Shelf-level OOS & \textbf{0.968} & \textbf{0.968} & \textbf{0.968} \\
    \midrule
    Rack-level Local OOS & 0.625  & 0.563  & 0.592 \\
    Rack-level Global OOS & 0.668  & 0.672  & 0.670 \\
    Rack-level Global Masked OOS & 0.767 &  0.733 & 0.750\\
    \bottomrule
\end{tabular}
}
\vspace{-15pt}
\end{table}

\noindent\textbf{Failure Analysis.} 
Figure~\ref{failure} summarizes 24 bin-level failure cases observed in our best ShelfOOSVLM configuration:
\begin{itemize}
    \item \textbf{Unrecognized Nearby Product} – A nearby product is either skipped or misidentified. An example is in Fig.~\ref{failure1}.
    \item \textbf{Wrong Index from Nearby Product} – The nearby product is correctly recognized, but its index is incorrect (e.g., when multiple same items are grouped together) or does not match the planogram index.
    \item \textbf{OOS Box Error} – OOS boxes are missing, merged, or split incorrectly.
    \item \textbf{Planogram Conflict} – The displayed products conflict with the planogram, particularly in their arrangement order or due to missing items.
    \item \textbf{Other Errors} – Includes incomplete and exceeding shelf segmentation or other miscellaneous issues.
\end{itemize}
This analysis indicates that failures stem from three main sources: inaccurate visual understanding, incorrect index reasoning, or low-quality inputs. 

\noindent\textbf{Rack OOS Prediction.}  
Table~\ref{rack} compares OOS prediction performance using rack-level versus shelf-level images. We evaluate the following rack-level configurations:  
\begin{itemize}
    \item \textbf{Rack-level OOS Local:} Uses OOS boxes for the entire rack together with the rack planogram and catalog images. The rack image includes neighboring racks and background context. Bin indexing follows a local format, e.g., \texttt{ShelfA.Bin1}, \dots, \texttt{ShelfB.Bin2}, \dots  
    \item \textbf{Rack-level OOS Global:} Same as the local configuration, except that bin indexing follows a global format, e.g., \texttt{Bin1}, \dots, \texttt{Bin81}, \dots
    \item \textbf{Rack-level OOS Global Masked:} Same as the global configuration, except that non-target regions (e.g., nearby racks and background) are masked out.  
\end{itemize}

The results show that rack-level OOS prediction underperforms shelf-level prediction. Our further analysis suggests two main factors leading to rack-level failures:  
(1) the VLM frequently confuses neighboring shelves, leading to incorrect merging of adjacent shelves or splitting OOS boxes from the same shelf across different shelves; and  
(2) rack images must be downscaled, which makes product text and price tags ambiguous. Note that rack-level inputs also differ in resolution, context, bin indexing, and catalog-image use, which can confound this comparison.

\noindent\textbf{Limitations.} ShelfOOS covers a single store with mostly near-frontal views, and we evaluate only one proprietary VLM, so generalization to other stores, viewpoints, and models remains untested. Since the CoT in our framework is intended mainly for interpretability, we do not ablate its effect on performance. Finally, our experiments use annotated OOS boxes and do not evaluate spurious (false-positive) boxes from an upstream detector, to which filled masks may be more vulnerable.

\section{Conclusions}
We presented a structured multi-modal prompting framework for zero-shot vision-language reasoning in complex retail scenes, instantiated as \textbf{ShelfOOSVLM} on OOS prediction. Using annotated OOS boxes as the expert OOS-detector outputs, ShelfOOSVLM achieves 96.8\% product-level precision and recall, substantially outperforming SAM-CLIP, SAM-DINOv3, and YOLOv11-CLIP pipelines, and our ablations reveal prompt-design principles—filled OOS masks, ordered planogram text, and careful catalog-image use—for VLM-based retail reasoning. Accuracy stems from both the VLM's fine-grained identification, effective even without OOS boxes, and the structured inputs, which indicate where products are missing and what should be there. Failure analysis and rack-level results suggest that decomposing racks into shelf rows is key, as current VLMs struggle with dense, multi-row spatial reasoning, frequently confusing adjacent shelves and splitting OOS regions across rows. This motivates future work on dense multi-row spatial reasoning and tighter detector–VLM co-design for retail.


\vfill 
{
    \small
    \bibliographystyle{ieeenat_fullname}
    \bibliography{main}

@String(CVPR= {IEEE Conf. Comput. Vis. Pattern Recog.})

@String(ICCV= {Int. Conf. Comput. Vis.})

@String(AAAI = {AAAI})

@String(CVPR  = {CVPR})

@String(ICCV  = {ICCV})

@inproceedings{kirillov2023segment,
  title={Segment anything},
  author={Kirillov, Alexander and Mintun, Eric and Ravi, Nikhila and Mao, Hanzi and Rolland, Chloe and Gustafson, Laura and Xiao, Tete and Whitehead, Spencer and Berg, Alexander C and Lo, Wan-Yen and others},
  booktitle={2023 IEEE/CVF international conference on computer vision (ICCV)},
  pages={3992--4003},
  year={2023},
  organization={IEEE}
}

@inproceedings{radford2021learning,
  title={Learning transferable visual models from natural language supervision},
  author={Radford, Alec and Kim, Jong Wook and Hallacy, Chris and Ramesh, Aditya and Goh, Gabriel and Agarwal, Sandhini and Sastry, Girish and Askell, Amanda and Mishkin, Pamela and Clark, Jack and others},
  booktitle={International conference on machine learning},
  pages={8748--8763},
  year={2021},
  organization={PmLR}
}

@article{wei2020deep,
  title={Deep learning for retail product recognition: Challenges and techniques},
  author={Wei, Yuchen and Tran, Son and Xu, Shuxiang and Kang, Byeong and Springer, Matthew},
  journal={Computational intelligence and neuroscience},
  volume={2020},
  number={1},
  pages={8875910},
  year={2020},
  publisher={Wiley Online Library}
}

@inproceedings{goldman2019precise,
  title={Precise detection in densely packed scenes},
  author={Goldman, Eran and Herzig, Roei and Eisenschtat, Aviv and Goldberger, Jacob and Hassner, Tal},
  booktitle={2019 IEEE/CVF Conference on Computer Vision and Pattern Recognition (CVPR)},
  pages={5222--5231},
  year={2019},
  organization={IEEE}
}

@inproceedings{cai2021rethinking,
  title={Rethinking object detection in retail stores},
  author={Cai, Yuanqiang and Wen, Longyin and Zhang, Libo and Du, Dawei and Wang, Weiqiang},
  booktitle={Proceedings of the AAAI Conference on Artificial Intelligence},
  volume={35},
  number={2},
  pages={947--954},
  year={2021}
}

@inproceedings{chen2022unitail,
  title={Unitail: detecting, reading, and matching in retail scene},
  author={Chen, Fangyi and Zhang, Han and Li, Zaiwang and Dou, Jiachen and Mo, Shentong and Chen, Hao and Zhang, Yongxin and Ahmed, Uzair and Zhu, Chenchen and Savvides, Marios},
  booktitle={European Conference on Computer Vision},
  pages={705--722},
  year={2022},
  organization={Springer}
}

@article{ravi2024sam,
  title={Sam 2: Segment anything in images and videos},
  author={Ravi, Nikhila and Gabeur, Valentin and Hu, Yuan-Ting and Hu, Ronghang and Ryali, Chaitanya and Ma, Tengyu and Khedr, Haitham and R{\"a}dle, Roman and Rolland, Chloe and Gustafson, Laura and others},
  journal={arXiv preprint arXiv:2408.00714},
  year={2024}
}

@article{melek2024datasets,
title = {Datasets and methods of product recognition on grocery shelf images using computer vision and machine learning approaches: An exhaustive literature review},
journal = {Engineering Applications of Artificial Intelligence},
volume = {133},
pages = {108452},
year = {2024},
issn = {0952-1976},
author = {Ceren Gülra Melek and Elena {Battini Sönmez} and Songül Varlı},
}

@article{pietrini2024shelf,
  title={Shelf Management: A deep learning-based system for shelf visual monitoring},
  author={Pietrini, Rocco and Paolanti, Marina and Mancini, Adriano and Frontoni, Emanuele and Zingaretti, Primo},
  journal={Expert Systems with Applications},
  volume={255},
  pages={124635},
  year={2024},
  publisher={Elsevier}
}

@article{wei2019rpc,
  title={RPC: A large-scale retail product checkout dataset},
  author={Wei, Xiu-Shen and Cui, Quan and Yang, Lei and Wang, Peng and Liu, Lingqiao},
  journal={arXiv preprint arXiv:1901.07249},
  year={2019}
}

@inproceedings{george2014recognizing,
  title={Recognizing products: A per-exemplar multi-label image classification approach},
  author={George, Marian and Floerkemeier, Christian},
  booktitle={European Conference on Computer Vision},
  pages={440--455},
  year={2014},
  organization={Springer}
}

@inproceedings{varol2015toward,
  title={Toward retail product recognition on grocery shelves},
  author={Varol, G{\"u}l and Kuzu, R{\i}dvan Salih},
  booktitle={Sixth International Conference on Graphic and Image Processing (ICGIP 2014)},
  volume={9443},
  pages={46--52},
  year={2015},
  organization={SPIE}
}

@inproceedings{NEURIPS2023_6dcf277e,
 author = {Liu, Haotian and Li, Chunyuan and Wu, Qingyang and Lee, Yong Jae},
 booktitle = {Advances in Neural Information Processing Systems},
 doi = {10.52202/075280-1516},
 editor = {A. Oh and T. Naumann and A. Globerson and K. Saenko and M. Hardt and S. Levine},
 pages = {34892--34916},
 publisher = {Curran Associates, Inc.},
 title = {Visual Instruction Tuning},
 volume = {36},
 year = {2023}
}

@article{team2023gemini,
  title={Gemini: a family of highly capable multimodal models},
  author={Team, Gemini and Anil, Rohan and Borgeaud, Sebastian and Alayrac, Jean-Baptiste and Yu, Jiahui and Soricut, Radu and Schalkwyk, Johan and Dai, Andrew M and Hauth, Anja and Millican, Katie and others},
  journal={arXiv preprint arXiv:2312.11805},
  year={2023}
}

@article{achiam2023gpt,
      title={GPT-4 Technical Report}, 
      author={OpenAI and Josh Achiam and Steven Adler and Sandhini Agarwal and Lama Ahmad and Ilge Akkaya and Florencia Leoni Aleman and Diogo Almeida and Janko Altenschmidt and Sam Altman and Shyamal Anadkat and Red Avila and Igor Babuschkin and Suchir Balaji and Valerie Balcom and Paul Baltescu and Haiming Bao and Mohammad Bavarian and Jeff Belgum and Irwan Bello and Jake Berdine and Gabriel Bernadett-Shapiro and Christopher Berner and Lenny Bogdonoff and Oleg Boiko and Madelaine Boyd and Anna-Luisa Brakman and Greg Brockman and Tim Brooks and Miles Brundage and Kevin Button and Trevor Cai and Rosie Campbell and Andrew Cann and Brittany Carey and Chelsea Carlson and Rory Carmichael and Brooke Chan and Che Chang and Fotis Chantzis and Derek Chen and Sully Chen and Ruby Chen and Jason Chen and Mark Chen and Ben Chess and Chester Cho and Casey Chu and Hyung Won Chung and Dave Cummings and Jeremiah Currier and Yunxing Dai and Cory Decareaux and Thomas Degry and Noah Deutsch and Damien Deville and Arka Dhar and David Dohan and Steve Dowling and Sheila Dunning and Adrien Ecoffet and Atty Eleti and Tyna Eloundou and David Farhi and Liam Fedus and Niko Felix and Simón Posada Fishman and Juston Forte and Isabella Fulford and Leo Gao and Elie Georges and Christian Gibson and Vik Goel and Tarun Gogineni and Gabriel Goh and Rapha Gontijo-Lopes and Jonathan Gordon and Morgan Grafstein and Scott Gray and Ryan Greene and Joshua Gross and Shixiang Shane Gu and Yufei Guo and Chris Hallacy and Jesse Han and Jeff Harris and Yuchen He and Mike Heaton and Johannes Heidecke and Chris Hesse and Alan Hickey and Wade Hickey and Peter Hoeschele and Brandon Houghton and Kenny Hsu and Shengli Hu and Xin Hu and Joost Huizinga and Shantanu Jain and Shawn Jain and Joanne Jang and Angela Jiang and Roger Jiang and Haozhun Jin and Denny Jin and Shino Jomoto and Billie Jonn and Heewoo Jun and Tomer Kaftan and Łukasz Kaiser and Ali Kamali and Ingmar Kanitscheider and Nitish Shirish Keskar and Tabarak Khan and Logan Kilpatrick and Jong Wook Kim and Christina Kim and Yongjik Kim and Jan Hendrik Kirchner and Jamie Kiros and Matt Knight and Daniel Kokotajlo and Łukasz Kondraciuk and Andrew Kondrich and Aris Konstantinidis and Kyle Kosic and Gretchen Krueger and Vishal Kuo and Michael Lampe and Ikai Lan and Teddy Lee and Jan Leike and Jade Leung and Daniel Levy and Chak Ming Li and Rachel Lim and Molly Lin and Stephanie Lin and Mateusz Litwin and Theresa Lopez and Ryan Lowe and Patricia Lue and Anna Makanju and Kim Malfacini and Sam Manning and Todor Markov and Yaniv Markovski and Bianca Martin and Katie Mayer and Andrew Mayne and Bob McGrew and Scott Mayer McKinney and Christine McLeavey and Paul McMillan and Jake McNeil and David Medina and Aalok Mehta and Jacob Menick and Luke Metz and Andrey Mishchenko and Pamela Mishkin and Vinnie Monaco and Evan Morikawa and Daniel Mossing and Tong Mu and Mira Murati and Oleg Murk and David Mély and Ashvin Nair and Reiichiro Nakano and Rajeev Nayak and Arvind Neelakantan and Richard Ngo and Hyeonwoo Noh and Long Ouyang and Cullen O'Keefe and Jakub Pachocki and Alex Paino and Joe Palermo and Ashley Pantuliano and Giambattista Parascandolo and Joel Parish and Emy Parparita and Alex Passos and Mikhail Pavlov and Andrew Peng and Adam Perelman and Filipe de Avila Belbute Peres and Michael Petrov and Henrique Ponde de Oliveira Pinto and Michael and Pokorny and Michelle Pokrass and Vitchyr H. Pong and Tolly Powell and Alethea Power and Boris Power and Elizabeth Proehl and Raul Puri and Alec Radford and Jack Rae and Aditya Ramesh and Cameron Raymond and Francis Real and Kendra Rimbach and Carl Ross and Bob Rotsted and Henri Roussez and Nick Ryder and Mario Saltarelli and Ted Sanders and Shibani Santurkar and Girish Sastry and Heather Schmidt and David Schnurr and John Schulman and Daniel Selsam and Kyla Sheppard and Toki Sherbakov and Jessica Shieh and Sarah Shoker and Pranav Shyam and Szymon Sidor and Eric Sigler and Maddie Simens and Jordan Sitkin and Katarina Slama and Ian Sohl and Benjamin Sokolowsky and Yang Song and Natalie Staudacher and Felipe Petroski Such and Natalie Summers and Ilya Sutskever and Jie Tang and Nikolas Tezak and Madeleine B. Thompson and Phil Tillet and Amin Tootoonchian and Elizabeth Tseng and Preston Tuggle and Nick Turley and Jerry Tworek and Juan Felipe Cerón Uribe and Andrea Vallone and Arun Vijayvergiya and Chelsea Voss and Carroll Wainwright and Justin Jay Wang and Alvin Wang and Ben Wang and Jonathan Ward and Jason Wei and CJ Weinmann and Akila Welihinda and Peter Welinder and Jiayi Weng and Lilian Weng and Matt Wiethoff and Dave Willner and Clemens Winter and Samuel Wolrich and Hannah Wong and Lauren Workman and Sherwin Wu and Jeff Wu and Michael Wu and Kai Xiao and Tao Xu and Sarah Yoo and Kevin Yu and Qiming Yuan and Wojciech Zaremba and Rowan Zellers and Chong Zhang and Marvin Zhang and Shengjia Zhao and Tianhao Zheng and Juntang Zhuang and William Zhuk and Barret Zoph},
      journal={arXiv preprint arXiv:2303.08774},
      year={2023}
}

@inproceedings{liu2024improved,
  title={Improved baselines with visual instruction tuning},
  author={Liu, Haotian and Li, Chunyuan and Li, Yuheng and Lee, Yong Jae},
  booktitle={2024 IEEE/CVF Conference on Computer Vision and Pattern Recognition (CVPR)},
  pages={26286--26296},
  year={2024},
  organization={IEEE}
}

@article{app13052871,
  title={A review of recent advances and challenges in grocery label detection and recognition},
  author={Guimar{\~a}es, V{\^a}nia and Nascimento, J{\'e}ssica and Viana, Paula and Carvalho, Pedro},
  journal={Applied Sciences},
  volume={13},
  number={5},
  pages={2871},
  year={2023},
  publisher={MDPI}
}

@inproceedings{geng2018fine,
  title={Fine-grained grocery product recognition by one-shot learning},
  author={Geng, Weidong and Han, Feilin and Lin, Jiangke and Zhu, Liuyi and Bai, Jieming and Wang, Suzhen and He, Lin and Xiao, Qiang and Lai, Zhangjiong},
  booktitle={Proceedings of the 26th ACM international conference on Multimedia},
  pages={1706--1714},
  year={2018}
}

@inproceedings{tur2024exploring,
  title={Exploring Fine-grained Retail Product Discrimination with Zero-shot Object Classification Using Vision-Language Models},
  author={Tur, Anil Osman and Conti, Alessandro and Beyan, Cigdem and Boscaini, Davide and Larcher, Roberto and Messelodi, Stefano and Poiesi, Fabio and Ricci, Elisa},
  booktitle={2024 IEEE 8th Forum on Research and Technologies for Society and Industry Innovation (RTSI)},
  pages={97--102},
  year={2024},
  organization={IEEE}
}

@inproceedings{schuhmann2022laionb,
  title={{LAION}-5B: An open large-scale dataset for training next generation image-text models},
  author={Christoph Schuhmann and
          Romain Beaumont and
          Richard Vencu and
          Cade W Gordon and
          Ross Wightman and
          Mehdi Cherti and
          Theo Coombes and
          Aarush Katta and
          Clayton Mullis and
          Mitchell Wortsman and
          Patrick Schramowski and
          Srivatsa R Kundurthy and
          Katherine Crowson and
          Ludwig Schmidt and
          Robert Kaczmarczyk and
          Jenia Jitsev},
  booktitle={Thirty-sixth Conference on Neural Information Processing Systems Datasets and Benchmarks Track},
  year={2022},
  url={https://openreview.net/forum?id=M3Y74vmsMcY}
}

@inproceedings{duan2024vlmevalkit,
  title={Vlmevalkit: An open-source toolkit for evaluating large multi-modality models},
  author={Duan, Haodong and Yang, Junming and Qiao, Yuxuan and Fang, Xinyu and Chen, Lin and Liu, Yuan and Dong, Xiaoyi and Zang, Yuhang and Zhang, Pan and Wang, Jiaqi and others},
  booktitle={Proceedings of the 32nd ACM international conference on multimedia},
  pages={11198--11201},
  year={2024}
}

@inproceedings{yue2024mmmu,
  title={Mmmu: A massive multi-discipline multimodal understanding and reasoning benchmark for expert agi},
  author={Yue, Xiang and Ni, Yuansheng and Zhang, Kai and Zheng, Tianyu and Liu, Ruoqi and Zhang, Ge and Stevens, Samuel and Jiang, Dongfu and Ren, Weiming and Sun, Yuxuan and others},
  booktitle={Proceedings of the IEEE/CVF Conference on Computer Vision and Pattern Recognition},
  pages={9556--9567},
  year={2024}
}

@article{wang2024smart,
  title={Smart customer service in unmanned retail store enhanced by large language model},
  author={Wang, Wang and Zhang, Ping and Sun, Changxia and Feng, Dengchao},
  journal={Scientific Reports},
  volume={14},
  number={1},
  pages={19838},
  year={2024},
  publisher={Nature Publishing Group UK London}
}

@article{srivastava2023retailklip,
  title={Retailklip: Finetuning openclip backbone using metric learning on a single gpu for zero-shot retail product image classification},
  author={Srivastava, Muktabh Mayank},
  journal={arXiv preprint arXiv:2312.10282},
  year={2023}
}

@article{chen2024relation,
  title={Relation labeling in product knowledge graphs with large language models for e-commerce},
  author={Chen, Jiao and Ma, Luyi and Li, Xiaohan and Xu, Jianpeng and Cho, Jason HD and Nag, Kaushiki and Korpeoglu, Evren and Kumar, Sushant and Achan, Kannan},
  journal={International Journal of Machine Learning and Cybernetics},
  volume={15},
  number={12},
  pages={5725--5743},
  year={2024},
  publisher={Springer}
}

@article{wei2022chain,
  title={Chain-of-thought prompting elicits reasoning in large language models},
  author={Wei, Jason and Wang, Xuezhi and Schuurmans, Dale and Bosma, Maarten and Xia, Fei and Chi, Ed and Le, Quoc V and Zhou, Denny and others},
  journal={Advances in neural information processing systems},
  volume={35},
  pages={24824--24837},
  year={2022}
}

@article{simeoni2025dinov3,
  title={Dinov3},
  author={Sim{\'e}oni, Oriane and Vo, Huy V and Seitzer, Maximilian and Baldassarre, Federico and Oquab, Maxime and Jose, Cijo and Khalidov, Vasil and Szafraniec, Marc and Yi, Seungeun and Ramamonjisoa, Micha{\"e}l and others},
  journal={arXiv preprint arXiv:2508.10104},
  year={2025}
}

@inproceedings{tonioni2017product,
  title={Product recognition in store shelves as a sub-graph isomorphism problem},
  author={Tonioni, Alessio and Di Stefano, Luigi},
  booktitle={International Conference on Image Analysis and Processing},
  pages={682--693},
  year={2017},
  organization={Springer}
}

@article{yucel2024planogram,
  title={Planogram compliance control via object detection, sequence alignment, and focused iterative search},
  author={Y{\"u}cel, M Erkin and {\"U}nsalan, Cem},
  journal={Multimedia Tools and Applications},
  volume={83},
  number={8},
  pages={24815--24839},
  year={2024},
  publisher={Springer}
}

@article{liu2016planogram,
  title={Planogram compliance checking based on detection of recurring patterns},
  author={Liu, Song and Li, Wanqing and Davis, Stephen and Ritz, Christian and Tian, Hongda},
  journal={IEEE MultiMedia},
  volume={23},
  number={2},
  pages={54--63},
  year={2016},
  publisher={IEEE}
}

@inproceedings{rosado2016supervised,
  title={Supervised learning for Out-of-Stock detection in panoramas of retail shelves},
  author={Rosado, Lu{\'\i}s and Gon{\c{c}}alves, Jo{\~a}o and Costa, Jo{\~a}o and Ribeiro, David and Soares, Filipe},
  booktitle={2016 IEEE International Conference on Imaging Systems and Techniques (IST)},
  pages={406--411},
  year={2016},
  organization={IEEE}
}

@inproceedings{chen2019out,
  title={Out-of-stock detection based on deep learning},
  author={Chen, Jun and Wang, Shu-Lin and Lin, Hong-Li},
  booktitle={International Conference on Intelligent Computing},
  pages={228--237},
  year={2019},
  organization={Springer}
}

@INPROCEEDINGS{de2023autonomous,
  author={Simone, Giuseppe De and Foggia, Pasquale and Saggese, Alessia and Vento, Mario},
  booktitle={2023 IEEE/CVF International Conference on Computer Vision Workshops (ICCVW)}, 
  title={Autonomous mobile robot for automatic out of stock detection in a supermarket}, 
  year={2023},
  volume={},
  number={},
  pages={1821-1830},
}

@article{khanam2024yolov11,
  title={Yolov11: An overview of the key architectural enhancements},
  author={Khanam, Rahima and Hussain, Muhammad},
  journal={arXiv preprint arXiv:2410.17725},
  year={2024}
}

@article{yang2023set,
  title={Set-of-mark prompting unleashes extraordinary visual grounding in gpt-4v},
  author={Yang, Jianwei and Zhang, Hao and Li, Feng and Zou, Xueyan and Li, Chunyuan and Gao, Jianfeng},
  journal={arXiv preprint arXiv:2310.11441},
  year={2023}
}

@inproceedings{shtedritski2023does,
  title={What does clip know about a red circle? visual prompt engineering for vlms},
  author={Shtedritski, Aleksandar and Rupprecht, Christian and Vedaldi, Andrea},
  booktitle={Proceedings of the IEEE/CVF International Conference on Computer Vision},
  pages={11987--11997},
  year={2023}
}

@inproceedings{guo2024regiongpt,
  title={Regiongpt: Towards region understanding vision language model},
  author={Guo, Qiushan and De Mello, Shalini and Yin, Hongxu and Byeon, Wonmin and Cheung, Ka Chun and Yu, Yizhou and Luo, Ping and Liu, Sifei},
  booktitle={2024 IEEE/CVF Conference on Computer Vision and Pattern Recognition (CVPR)},
  pages={13796--13806},
  year={2024},
  organization={IEEE}
}

@article{cheng2024spatialrgpt,
  title={Spatialrgpt: Grounded spatial reasoning in vision-language models},
  author={Cheng, An-Chieh and Yin, Hongxu and Fu, Yang and Guo, Qiushan and Yang, Ruihan and Kautz, Jan and Wang, Xiaolong and Liu, Sifei},
  journal={Advances in Neural Information Processing Systems},
  volume={37},
  pages={135062--135093},
  year={2024}
}

@inproceedings{gupta2023visual,
  title={Visual programming: Compositional visual reasoning without training},
  author={Gupta, Tanmay and Kembhavi, Aniruddha},
  booktitle={2023 IEEE/CVF Conference on Computer Vision and Pattern Recognition (CVPR)},
  pages={14953--14962},
  year={2023},
  organization={IEEE}
}

@article{shao2024visual,
  title={Visual cot: Advancing multi-modal language models with a comprehensive dataset and benchmark for chain-of-thought reasoning},
  author={Shao, Hao and Qian, Shengju and Xiao, Han and Song, Guanglu and Zong, Zhuofan and Wang, Letian and Liu, Yu and Li, Hongsheng},
  journal={Advances in Neural Information Processing Systems},
  volume={37},
  pages={8612--8642},
  year={2024}
}

@misc{anthropic2025claude37,
  author = {{Anthropic}},
  title = {{Claude 3.7 Sonnet} and {Claude Code}},
  howpublished = {\url{https://www.anthropic.com/news/claude-3-7-sonnet}},
  year = {2025}
}
}

\clearpage
\setcounter{page}{1}
\maketitlesupplementary

\section{ShelfOOS Dataset Statistics}
\begin{figure}
    \centering
    \begin{subfigure}[b]{0.45\textwidth}
        \centering
        \includegraphics[width=\textwidth]{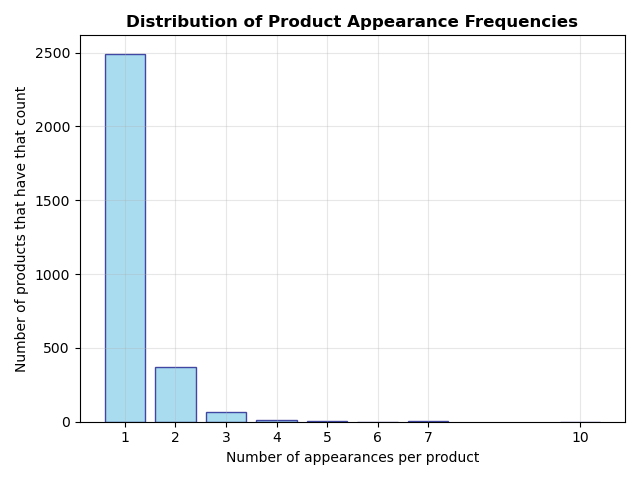}
        \caption{Product diversity}
        \label{fig:product_dist1}
    \end{subfigure}
    \begin{subfigure}[b]{0.45\textwidth}
        \centering
        \includegraphics[width=\textwidth]{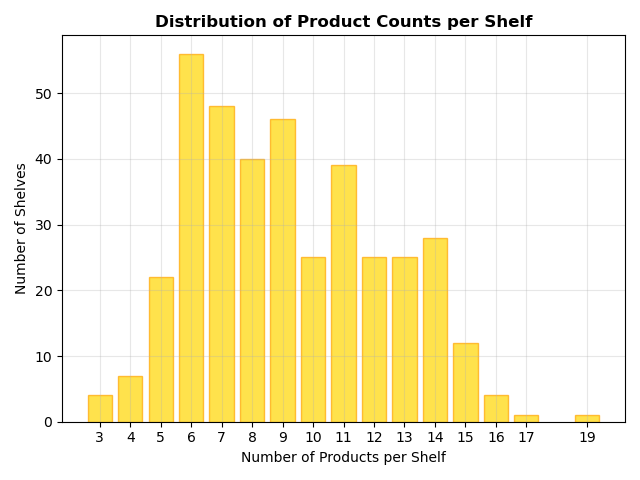}
        \caption{Product location distribution}
        \label{fig:product_dist2}
    \end{subfigure}
    \caption{ShelfOOS dataset statistics}
    \label{fig:analysis}
\end{figure}

To better understand the ShelfOOS dataset, we provide a detailed statistics of product diversity and location distribution in Fig.~\ref{fig:analysis}. This analysis highlights the diversity of products and the spatial distribution, demonstrating the robustness of our dataset.

\section{Prompt Design for VLM}\label{text_prompt}
We show the system and text prompts for VLM OOS prediction. The system prompt provides the task-specific chain-of-thought instruction:

\begin{lstlisting}[style=prompt]
You are a visual shelf inspection assistant.
Your task is to analyze a vertically stacked image that contains:
1. A planogram grid on top with N bins labeled 1 to N (left to right).
2. A shelf image below it showing real product placements.

Each bin in the grid corresponds to a specific product from the provided list. Your task is to:
- Align the product bins in the shelf image with the grid layout (1:N).
- Identify which bins are out-of-stock (OOS), marked with blue rectangles.
- Understand that price tags may cover multiple lanes.

Be aware:
- Number of shelf bins = number of products.
- Products from adjacent shelves may be visible but should be ignored.
- One price tag may correspond to more than one product lane, but correspond to at least one product lane.

Example output format is strictly defined below:

[Reasoning]
Here's the mapping of the out-of-stock (OOS) bins marked in blue (from left to right) to the planogram bins:

First blue box -> Bin X  
This empty space is located [brief explanation of spatial reasoning and neighboring products].  
The expected product here is [product name from the list], which is missing.

Second blue box -> Bin Y  
This empty space is [explanation and placement].  
The expected product here is [product name], but it is missing at this location.

[Final Output] Bin X, Bin Y
\end{lstlisting}

On the other hand, the input prompt supplies the query-specific information and requests the corresponding answer:

\begin{lstlisting}[style=prompt]
I have given you a shelf image and its corresponding planogram image in one image (stacked vertically). 
The shelf image and the planogram are not necessarily aligned. Number of product lanes should match the number of products I am giving you. 
Ignore any adjacent shelves. Price tags may correspond to multiple lanes.

There {plural} {num_oos_boxes} blue {label} representing {num_oos_boxes} out-of-stock products in the image ({image_name}).

Here is the list of expected {products_len} products on that shelf (left to right):
{products_text}

Give me the bin numbers of those {num_oos_boxes} out of stock products. 
\end{lstlisting}

\begin{figure}
    \centering
    \includegraphics[width=\linewidth]{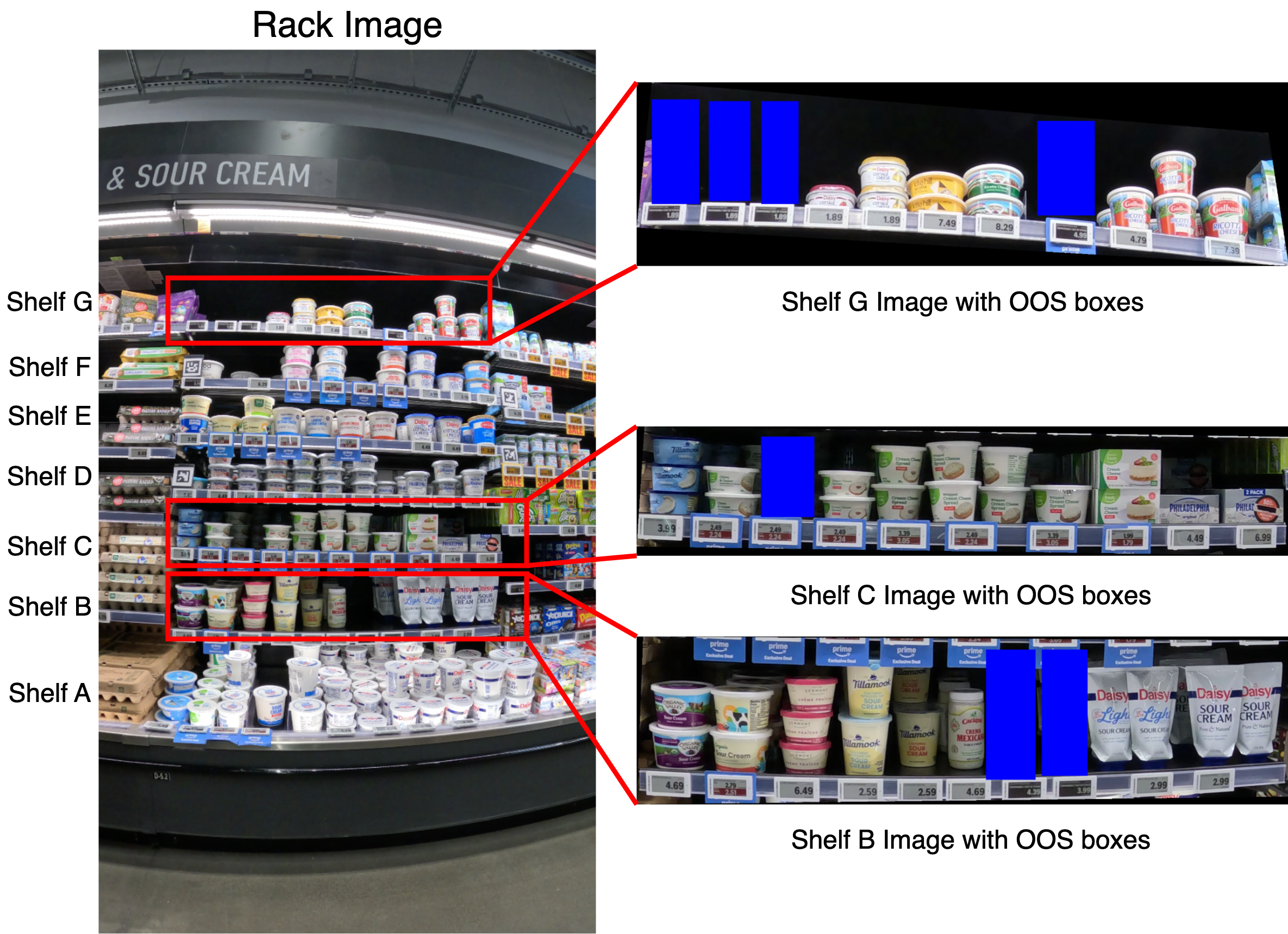}
    \caption{\textbf{Shelf Images Vs. Rack Images}}
    \label{rack2}
\end{figure}

\section{SAM-CLIP-OOS and SAM-DINOv3-OOS Pipeline Details}
The SAM-CLIP pipeline begins by applying SAM 2.1~\cite{ravi2024sam} to segment shelf images using the automatic mask generator\footnote{\url{https://github.com/facebookresearch/sam2}}. The raw masks include both product and non-product regions (e.g., price tags, shelf frames, and background). To remove non-product masks, we apply a heuristic rule-based filtering system consisting of the following steps (in order):
\begin{itemize}
    \item \textbf{Width filter:} Masks spanning at least 75\% of the shelf width are discarded.
    \item \textbf{Nested mask filter:} Masks fully contained within the bounding boxes of other masks are removed, with the enclosing mask taking over the region.
    \item \textbf{Area filter:} Only masks covering between 1.5\% and 20\% of the image area are retained.
    \item \textbf{Dark region filter:} Masks with a mean RGB intensity below 30 are discarded.
\end{itemize}
While we provide general filter thresholds from our experiments, some parameters (particularly those in the area and dark region filters) require fine-tuning for specific shelf configurations (e.g, small or dark products).

After filtering, the remaining masks are cropped to obtain candidate product images. For semantic alignment, we employ CLIP with the ViT-L/14 architecture and laion2b\_s32b\_b82k pretrained weights~\cite{schuhmann2022laionb}. Two types of matching are performed:
\begin{itemize}
    \item \textbf{Image–text matching:} Cropped product images are matched against product names. 
    \item \textbf{Image–catalog matching:} Cropped product images are matched against catalog images.
\end{itemize}
Cosine similarity is used as the matching score, and a threshold $\alpha$ is applied to distinguish positive from negative predictions. To ensure high precision in OOS detection, we set the threshold corresponding to a precision of 95\%.

\section{OOS Prediction Precision and Recall}

We define the notions of True Positive (TP), False Positive (FP), and False Negative (FN) for OOS prediction as follows:
\begin{itemize}
    \item \textbf{True Positive (TP):} The product/bin is OOS and the prediction is also OOS;
    \item \textbf{False Positive (FP):} The product/bin is in stock, but the prediction is OOS;
    \item \textbf{False Negative (FN):} The product/bin is OOS, but the prediction is in stock.
\end{itemize}

Based on these definitions, precision ($P$) and recall ($R$) are computed as:
\begin{equation}
    P = \frac{\textrm{TP}}{\textrm{TP} + \textrm{FP}}, 
    \quad 
    R = \frac{\textrm{TP}}{\textrm{TP} + \textrm{FN}}.
\end{equation}

\begin{figure}[]
\begin{subfigure}[b]{0.49\textwidth}
    \includegraphics[width=\textwidth]{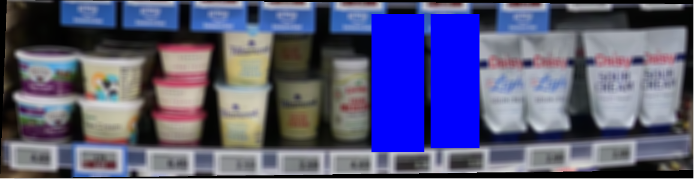}
    \caption{Gaussian blur with kernel size = 17.}
\end{subfigure}
\begin{subfigure}[b]{0.49\textwidth}
    \includegraphics[width=\textwidth]{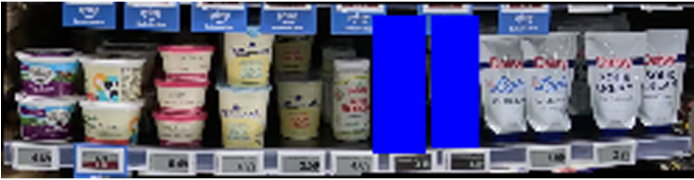}
    \caption{Resizing to enforce $H=64$ px.}
\end{subfigure}
\caption{\textbf{Visual Examples for Low Image Quality.}}
\label{low2}
\end{figure}

\section{OOS Bin-level Results}

\begin{figure*}[t]
\centering
\begin{subfigure}[b]{0.46\textwidth}
    \includegraphics[width=\textwidth]{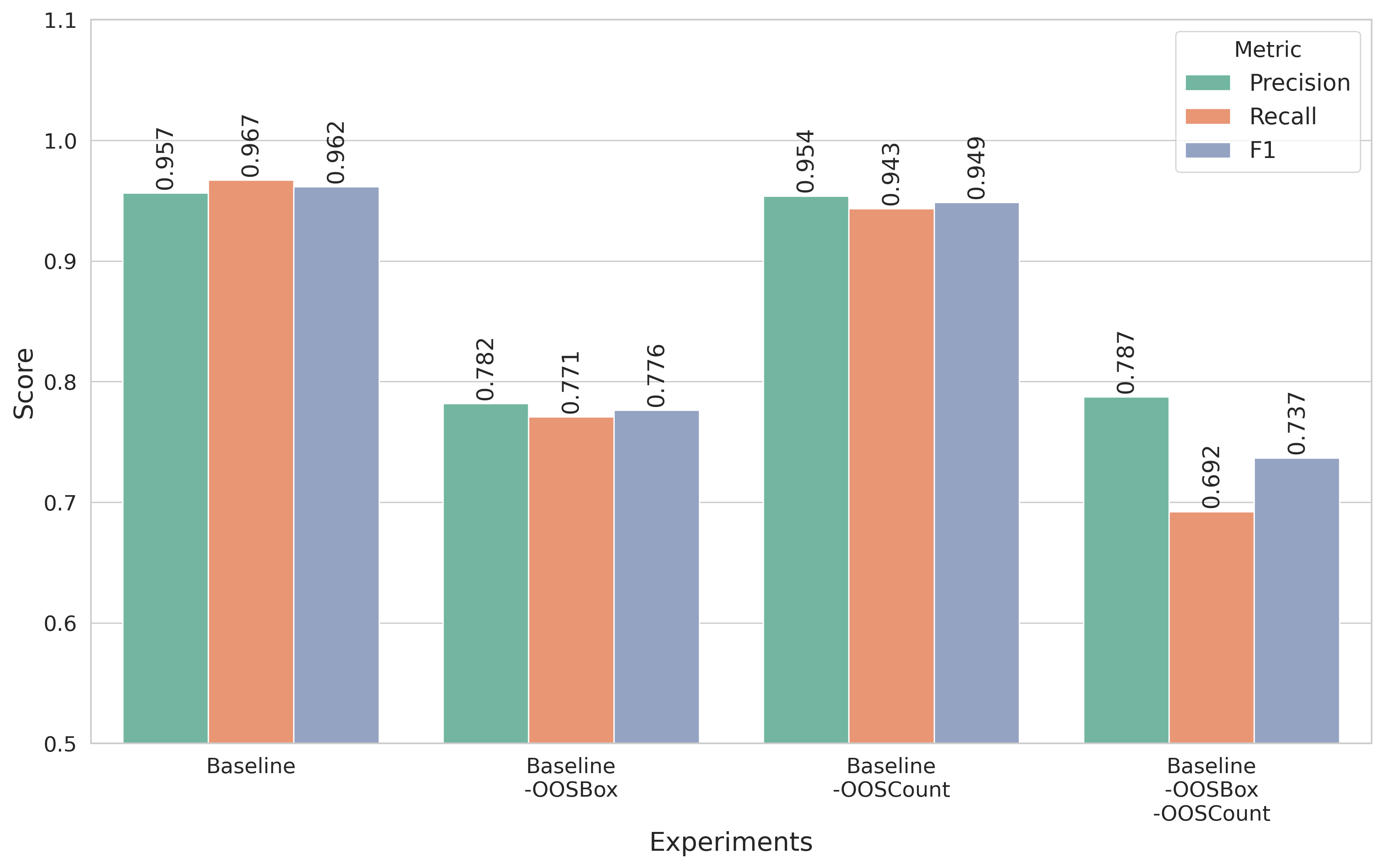}
    \caption{OOS box information removing experiments}
\end{subfigure}\hfill
\begin{subfigure}[b]{0.46\textwidth}
    \includegraphics[width=\textwidth]{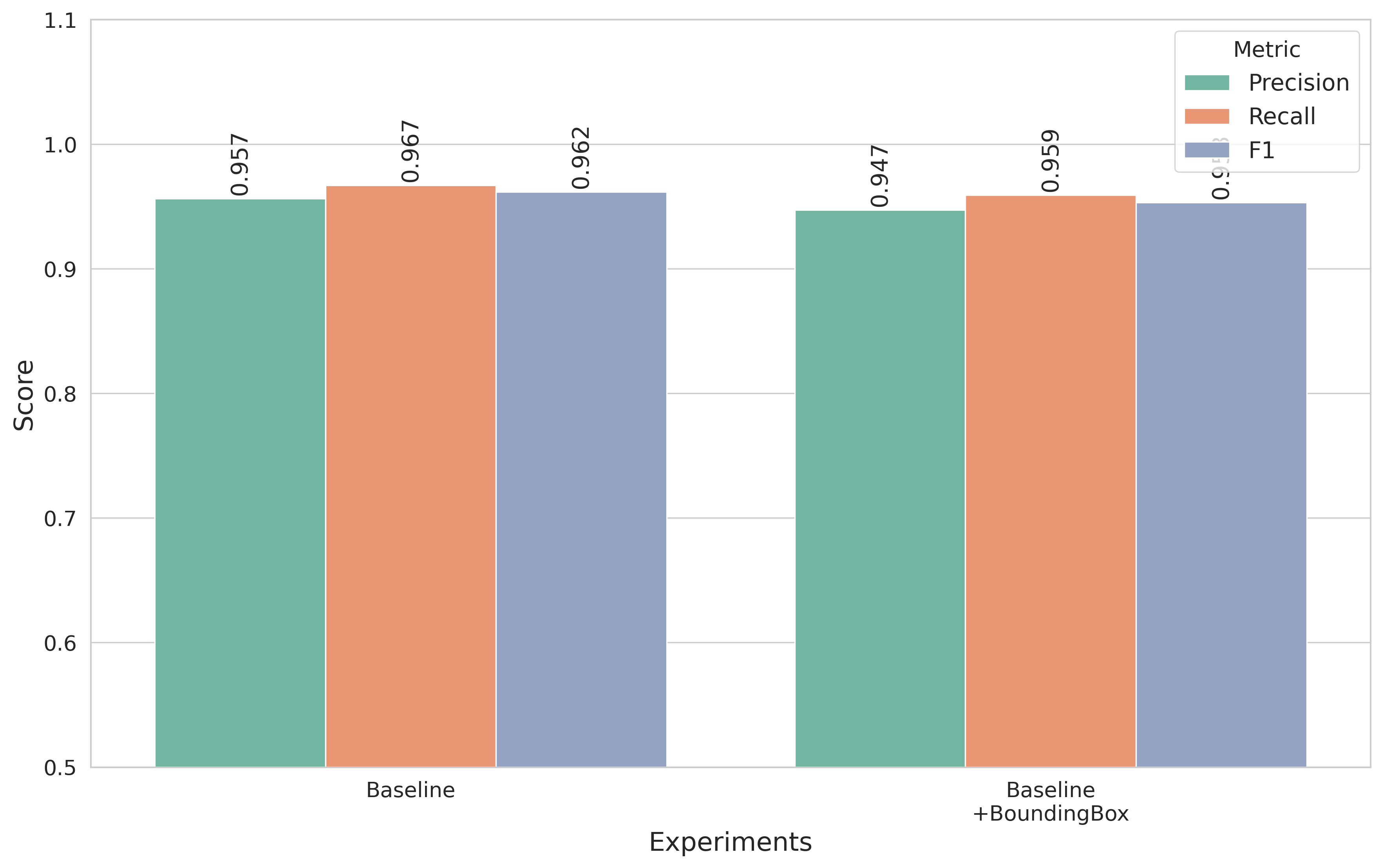}
    \caption{OOS box format experiments}
\end{subfigure}
\begin{subfigure}[b]{0.46\textwidth}
    \includegraphics[width=\textwidth]{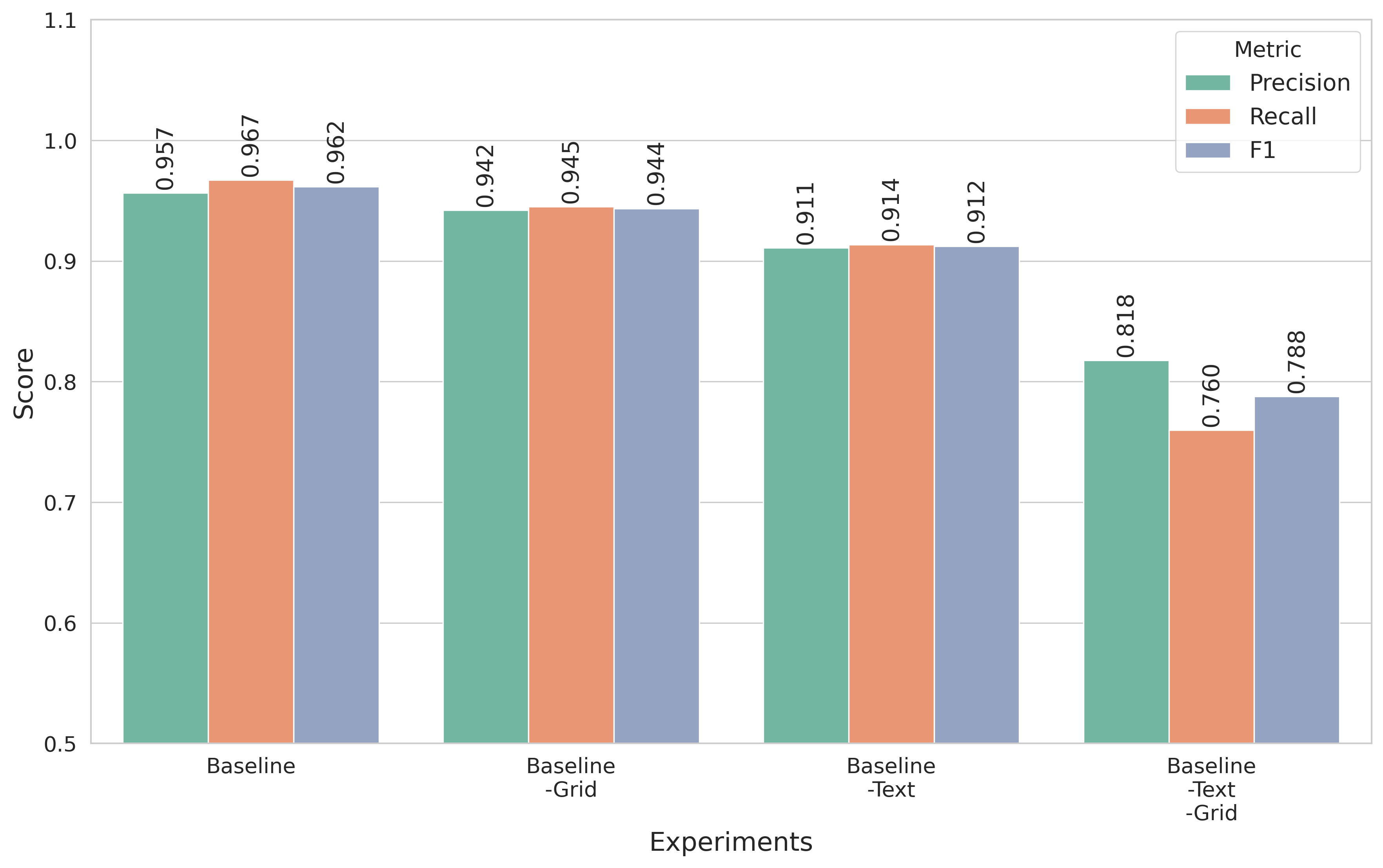}
    \caption{Planogram information removing experiments}
\end{subfigure}\hfill
\begin{subfigure}[b]{0.46\textwidth}
    \includegraphics[width=\textwidth]{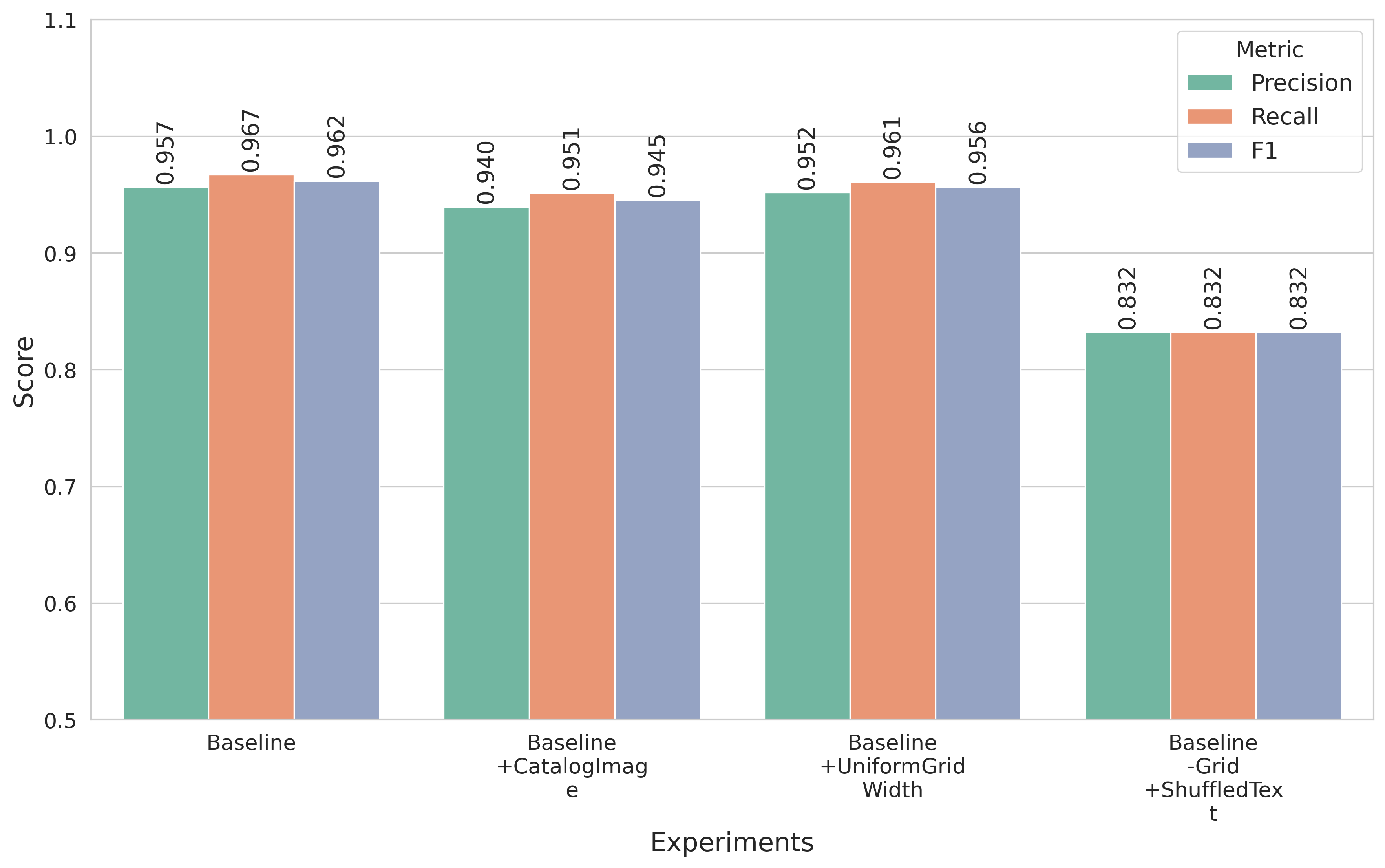}
    \caption{Planogram format experiments}
\end{subfigure}
\begin{subfigure}[b]{0.46\textwidth}
    \includegraphics[width=\textwidth]{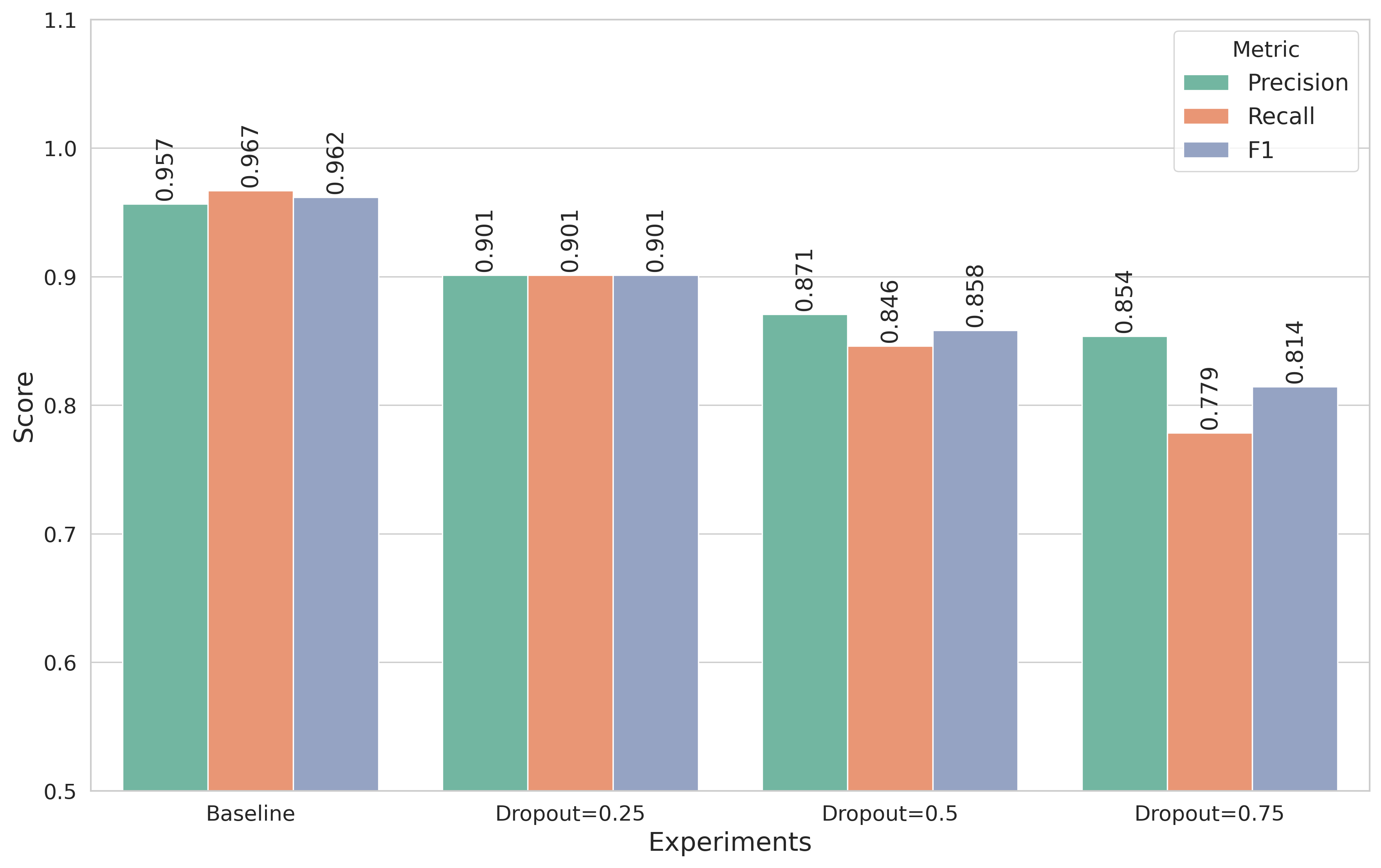}
    \caption{OOS box dropout experiments}
\end{subfigure}\hfill
\begin{subfigure}[b]{0.46\textwidth}
    \includegraphics[width=\textwidth]{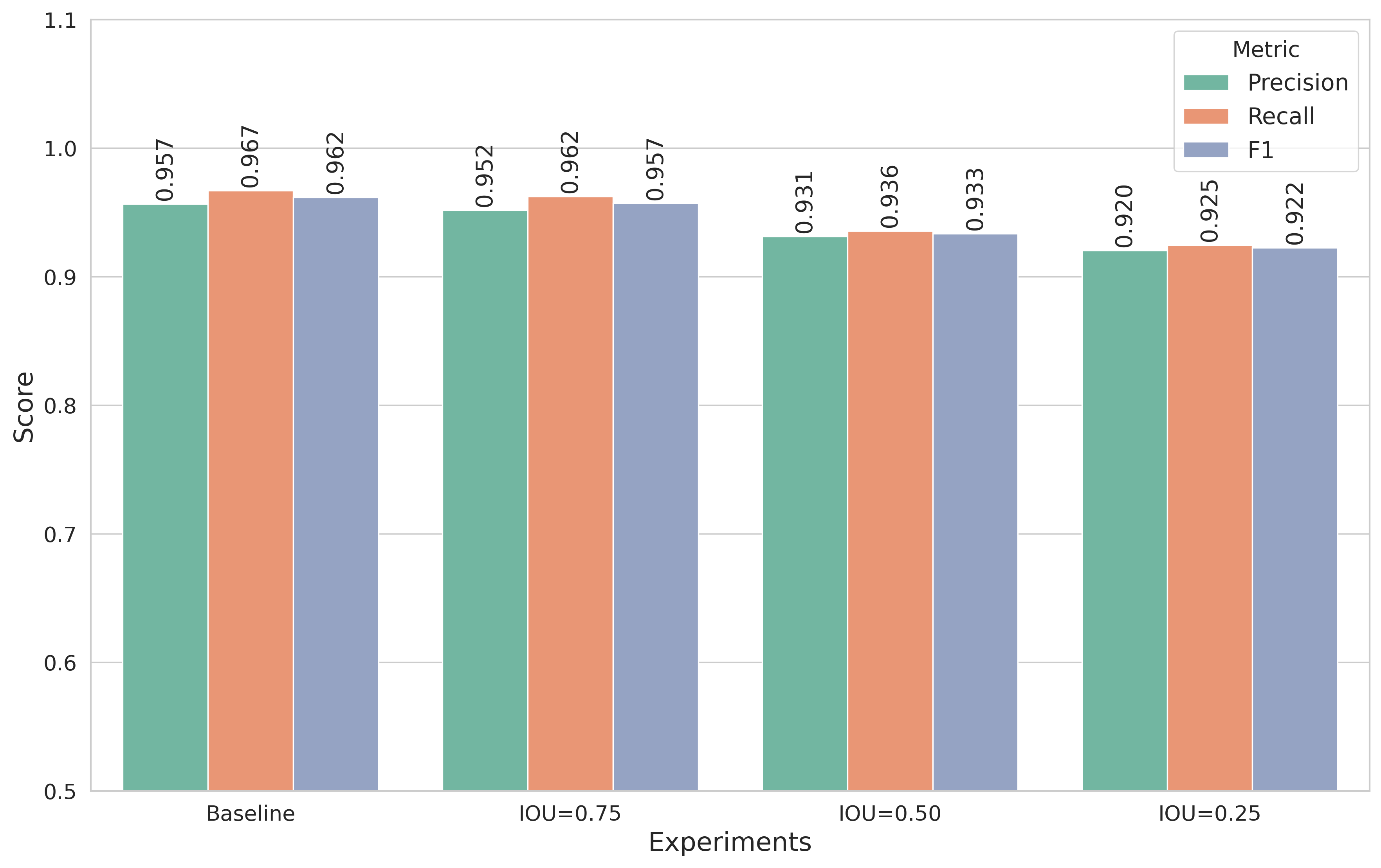}
    \caption{OOS box perturbation experiments}
\end{subfigure}
\begin{subfigure}[b]{0.46\textwidth}
    \includegraphics[width=\textwidth]{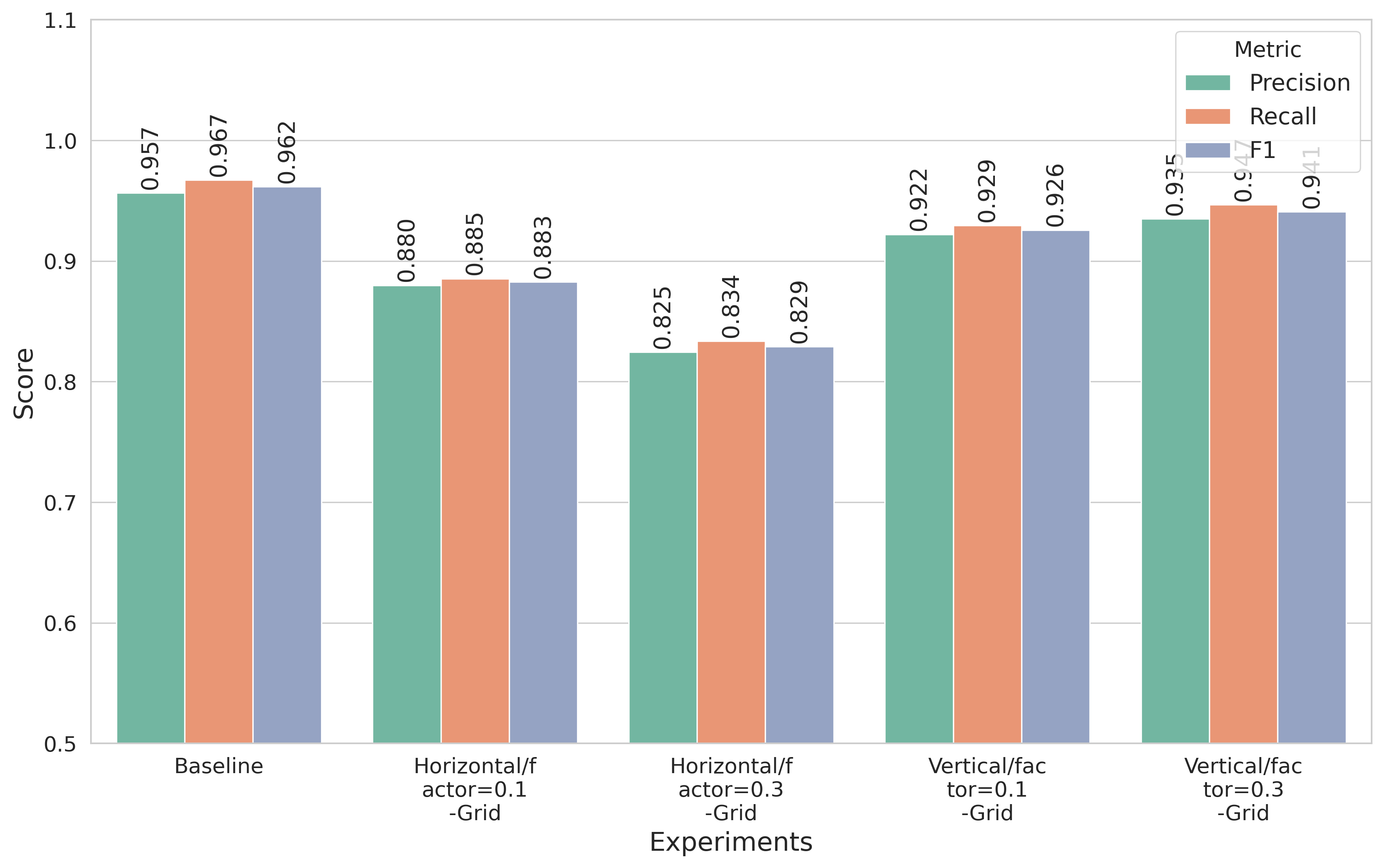}
    \caption{Shelf perturbation experiments}
\end{subfigure}\hfill
\begin{subfigure}[b]{0.46\textwidth}
    \includegraphics[width=\textwidth]{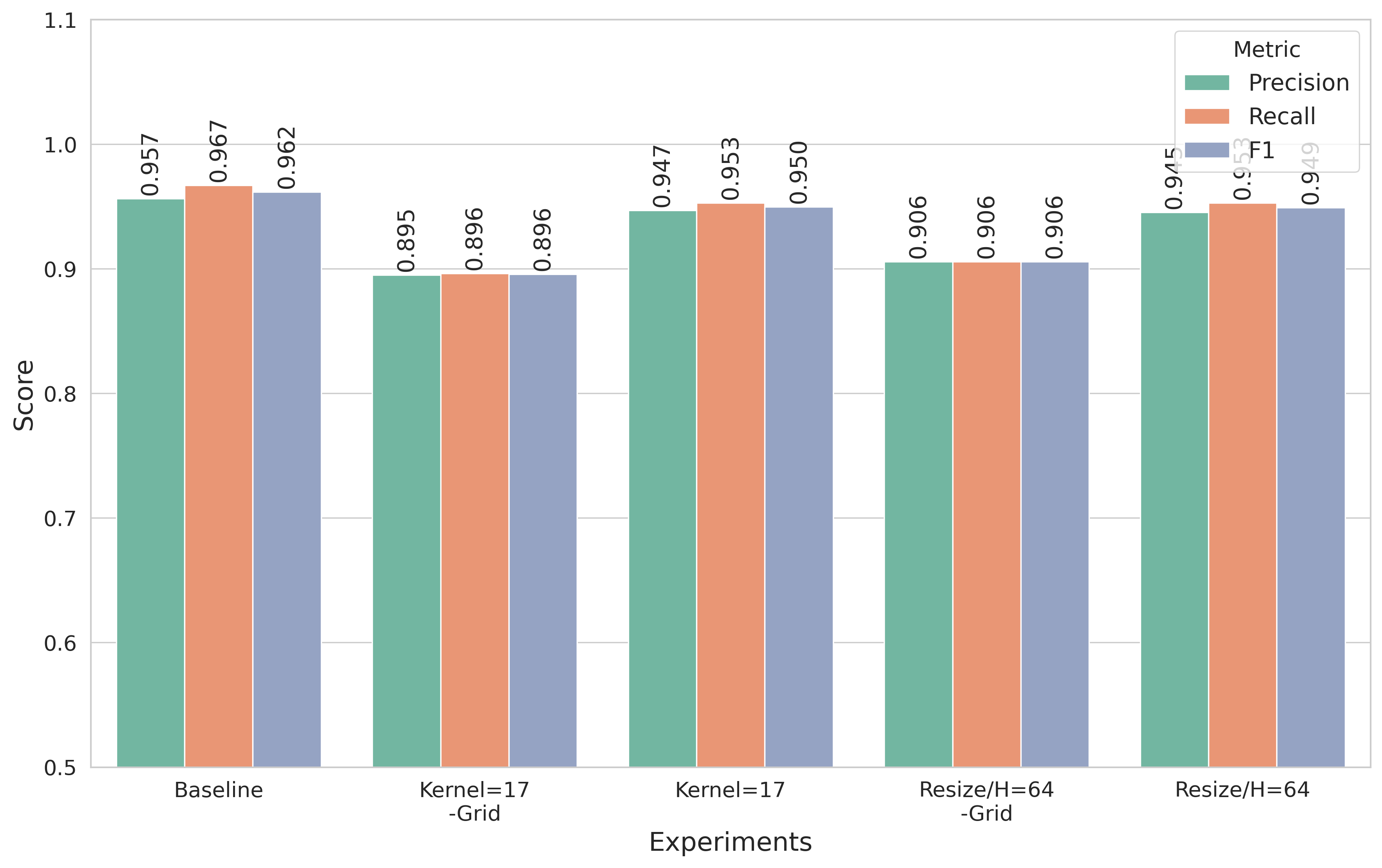}
    \caption{Low image quality experiments}
\end{subfigure}
\caption{\textbf{Bin-level ablation study and robustness evaluation.} In the experiment names, ``--'' indicates that specific information is removed, while ``+'' indicates that information is added or replaced.}
\label{bin}
\end{figure*}

In Fig.~\ref{bin}, we present the bin-level performance and compare it with the product-level performance. The results show that bin-level metrics follow trends similar to product-level metrics.

\section{Shelf Images Vs. Rack Images}

In Fig.~\ref{rack2}, we show the visual comparison between shelf and rack images. The resolution of rack images is $2988\times5312$.

\section{Visual Examples for Low Image Quality}

In Fig.~\ref{low2}, we present visual examples from the robustness evaluation under low image quality conditions. Specifically, we apply Gaussian blur with a kernel size of 17 and introduce resizing artifacts by downscaling the images to a height of $H = 64$ px.

\end{document}